\documentclass[11pt]{article}

\usepackage[margin=1.0in]{geometry}
\usepackage{amsmath,amssymb,amsthm}
\usepackage{booktabs}
\usepackage{graphicx}
\usepackage{microtype}
\usepackage[round]{natbib}
\usepackage{hyperref}
\usepackage{xurl}
\usepackage[font=footnotesize,labelfont=bf]{caption}
\hypersetup{
  colorlinks=true,
  linkcolor=blue,
  citecolor=blue,
  urlcolor=blue,
  pdftitle={When Does Conformal Recalibration Improve Proper Scores? Location-Scale Normalization, Break-Even Thresholds, Oracle Inequalities, and Empirical Regimes},
  pdfauthor={Valery Manokhin}
}

\newtheorem{theorem}{Theorem}
\newtheorem{proposition}{Proposition}
\newtheorem{corollary}{Corollary}
\newtheorem{remark}{Remark}
\newtheorem{example}{Example}

\newcommand{\R}{\mathbb{R}}
\newcommand{\E}{\mathbb{E}}
\renewcommand{\Pr}{\mathbb{P}}
\newcommand{\KL}{\mathrm{KL}}
\newcommand{\Var}{\operatorname{Var}}
\newcommand{\given}{\,\vert\,}
\newcommand{\Law}{\mathcal{L}}
\newcommand{\ind}{\mathbf{1}}
\newcommand{\IS}{\mathrm{IS}}
\newcommand{\CRPS}{\mathrm{CRPS}}
\newcommand{\AUC}{\mathrm{AUC}}
\newcommand{\UNC}{\ensuremath{\mathrm{UNC}}}
\newcommand{\MCB}{\ensuremath{\mathrm{MCB}}}
\newcommand{\DSC}{\ensuremath{\mathrm{DSC}}}
\newcommand{\AMCE}{\ensuremath{\mathrm{AMCE}}}

\title{\textbf{When Does Conformal Recalibration Improve Proper Scores?}\\
\large Exact MCB--DSC Decomposition, Break-Even Thresholds, Score-Guided\\
Conformalization, and Cross-Modality Regimes}

\author{Valery Manokhin\\\small Independent Researcher\\\small \url{https://valeriy.ai}}
\date{December 25, 2026}

\begin{document}
\maketitle

\begin{abstract}
\noindent
When does post-hoc conformal recalibration improve proper scoring rules, and when does finite-sample estimation error or discrimination loss degrade them? We establish a unified theory bridging conformal prediction and proper scoring rules across densities, intervals, distributions, and class probabilities. First, we formalize the exact miscalibration--discrimination (MCB--DSC) criterion: conformal recalibration strictly improves expected proper score $S$ if and only if $\Delta\MCB > \Delta\DSC$. For fixed location--scale predictors $(\hat\mu, \hat\sigma)$, locally normalized scores replace the homoscedastic single-shape floor $I(R; X)$ by $I(Z; X)$ and remove parametric misspecification $\KL(\bar p_Z \,\|\, h_{\mathrm{param}})$. Second, global PIT recalibration yields nonnegative log-score gain $\KL(P_U \,\|\, \mathrm{Unif}[0,1])$ yet can strictly worsen raw-scale CRPS and every non-median quantile loss ($+1/945$ smooth; $+30.5\%$ two-regime). Third, for split CQR, we derive the exact break-even law $\mathcal{G}_{\IS} = ((b-\tau)^2 - D_n)/\alpha$: expected Interval Score improves precisely when initial coverage error exceeds $\sqrt{D_n}$ (e.g., $n=9$ CQR yields $\E[\IS_{0.2}] = 103/110 < 1$ from $[0,1]$ but worsens $[0.09,0.91]$), and $n \ge 33, 222, 899$ ($39, 229, 899$ for integer ranks) for $5, 2, 1$ pp errors at $\tau=0.90$. Fourth, we prove a finite-sample Venn--Abers oracle inequality ($\le 2\sqrt{2/N}$ log loss, $\le \sqrt{2/N}$ Brier) and $O(n^{-2})$ ROC AUC bounds, and introduce \texttt{ScoreGuidedConformal}, preserving exact split validity while preventing $\Delta\DSC$ collapse on bimodal laws. Controlled ablations, bimodal CORP audits, 240 tabular cells, TabArena-v0.1, 407 time-series datasets evaluated with multi-level fold AMCE, and 53 Lean~4.35 arithmetic identities accompany the theory.
\end{abstract}

\section{Introduction}

Conformal prediction \citep{papadopoulos2002inductive,vovk2005algorithmic,shafer2008tutorial} provides finite-sample, distribution-free validity guarantees under exchangeability. Over the past two decades, conformal regression and classification have moved well beyond unnormalized split residuals to locally normalized nonconformity scores \citep{papadopoulos2008normalized,papadopoulos2011regression,lei2018distribution}, Venn--Abers multiprobability predictors \citep{vovk2014venn}, Conformalized Quantile Regression (CQR) \citep{romano2019conformalized}, Conformal Predictive Systems (CPS) outputting full predictive distributions \citep{vovk2019nonparametric,vovk2020computationally,vovk2022universal}, and adaptive online wrappers for non-exchangeable time series \citep{gibbs2021adaptive,barber2023conformal,angelopoulos2023conformal,xu2023sequential}. Yet, as \citet{landsgesell2026distributional} recently observed, relatively little formal bridge has connected the conformal prediction literature with the forecasting literature on proper scoring rules \citep{gneiting2007strictly,brocker2009reliability,gneiting2013combining}.

This separation leaves a foundational question unanswered for both theory and deployment: whenever post-hoc conformal recalibration modifies the predictive object submitted for evaluation (densities, predictive CDFs, quantile intervals, or class probabilities), when does miscalibration reduction outweigh finite-sample estimation cost and discrimination loss, and when does it harm proper scoring rules?

This paper provides a unified answer bridging the conformal prediction lineage \citep{vovk2005algorithmic} and the proper scoring rule decomposition lineage \citep{murphy1973new,gneiting2007strictly,brocker2009reliability,dimitriadis2021stable,arnold2025isotonic} across six contributions, distinguishing clearly where classical decompositions are specialized versus where finite-sample results and methods are proved:
\begin{enumerate}
  \item \textbf{Single-shape projection optimality and normalized location--scale collapse (Sections~\ref{sec:identity}--\ref{sec:collapse}).} We separate three predictive objects frequently conflated in finite samples (population projection density $\tilde\pi_x$, finite-sample stepwise CPS CDF $\Pi_n$, and tail-regularized smoothed density $\hat\pi_n$), and prove in Theorem~\ref{thm:collapse} that for frozen $(\hat\mu, \hat\sigma)$, locally normalized scores $Z = (Y - \hat\mu(X)) / \hat\sigma(X)$ replace $I(R; X)$ by $I(Z; X)$ while removing parametric innovation misspecification $\KL(\bar p_Z \,\|\, h_{\mathrm{param}})$.
  \item \textbf{Exact MCB--DSC proper-score criterion and scale-weighted CRPS divergence (Section~\ref{sec:pit_scale}).} Formalizing the proper-score decomposition $\E[S(F_X, Y)] = \UNC(Y) + \MCB(F_X) - \DSC(F_X)$ \citep{murphy1973new,brocker2009reliability,dimitriadis2021stable}, Theorem~\ref{thm:mcb_dsc} establishes that conformal recalibration strictly improves expected proper score $S$ if and only if $\Delta\MCB > \Delta\DSC$, alongside its exact finite-sample isotonic CORP counterpart. Proposition~\ref{prop:recal} gives the exact unconditional log-score gain $\KL(P_U \,\|\, \mathrm{Unif}[0,1])$ of global PIT recalibration, whereas Proposition~\ref{prop:scale_crps} explains why raw-scale CRPS and quantile losses weight cases by forecast scale, producing a smooth counterexample raising expected CRPS by $+1/945$ and worsening every non-median quantile and central-grid WIS (alongside a $+30.5\%$ two-regime example). Proposition~\ref{prop:rank_crps} yields an exact $n \ge 4$ threshold for randomized rank calibrators.
  \item \textbf{General finite-sample split CQR break-even law and optimal shrinkage (Section~\ref{sec:cqr_breakeven}).} Theorem~\ref{thm:cqr_breakeven} derives the finite-sample expected Interval Score change of signed CQR, yielding the exact uniform break-even identity $\mathcal{G}_{\mathrm{IS}} = ((b-\tau)^2 - D_n)/\alpha$ with $D_n = \frac{p(1-p)}{n+2} + (p-\tau)^2$ and density-ratio bounds $[D_n/(\alpha M), D_n/(\alpha m)]$. Corollary~\ref{cor:onesd_shrink} interprets $\sqrt{D_n}$ as one standard deviation of realized split-conformal coverage (requiring $n \ge 33, 222, 899$ in general, or $n \ge 39, 229, 899$ among integer-rank sizes $(n+1)\tau \in \mathbb{Z}$, for $5, 2, 1$ percentage-point errors at $\tau = 0.90$) and proves that optimally shrunken adjustment $\lambda^* = e^2/(e^2+v)$ strictly beats both raw and full CQR in expected score at the price of coverage validity.
  \item \textbf{Classification oracle inequalities and ROC AUC bounds (Section~\ref{sec:classification}).} For Venn--Abers multiprobability calibration \citep{vovk2014venn}, Theorem~\ref{thm:va_oracle} establishes a finite-sample oracle inequality ($\le 2\sqrt{2/N}$ log loss, $\le \sqrt{2/N}$ Brier) matching a sharp $O(N^{-1/2})$ lower bound. For normalized label-conditional conformal ranks \citep{vovk2012conditional}, Proposition~\ref{prop:auc_bounds} proves the exact extreme-label identity $\E[\Delta\AUC] = \E[Y_{\min}-Y_{\max}] / (2(m_1+1)(m_0+1))$ ($O(n^{-2})$ mean) alongside an $O(n^{-1})$ single-realization bound.
  \item \textbf{Score-guided conformalization (\texttt{ScoreGuidedConformal}, Section~\ref{sec:score_guided}).} To prevent $\Delta\DSC$ collapse on covariate-dependent multimodal laws where residual CPS fails \citep{landsgesell2026distributional}, we introduce \texttt{ScoreGuidedConformal}, selecting conformity-score families strictly via out-of-fold proper-score minimization inside the training split before untouched split calibration. Proposition~\ref{prop:sgc_valid} proves exact preservation of conditional and marginal finite-sample validity $\ge 1 - \alpha$.
  \item \textbf{Cross-modality empirical verification and machine-checked identities (Section~\ref{sec:empirical}).} Controlled matched-$(\hat\mu, \hat\sigma)$ ablations, a 20-seed bimodal $R \not\perp X$ CORP MCB--DSC study, a 240-cell real tabular regression Pareto study, TabArena-v0.1 tabular classification FM results \citep{manokhin2026calibration}, and a 407-dataset time-series FM re-analysis \citep{manokhin2026causal} using multi-level fold-wise Absolute Marginal Coverage Error (\AMCE) test every regime without binary threshold artifacts. Fifty-three finite arithmetic and combinatorial identities are machine-checked in Lean~4.35 with zero \texttt{sorry} and zero custom axioms.
\end{enumerate}

\section{Single-Shape Residual Projection and Homoscedastic Regret}\label{sec:identity}

Throughout Sections~\ref{sec:identity} and~\ref{sec:collapse}, we measure expected log-score regret relative to an oracle conditional density $q^\star(y \given x)$ as expected Kullback--Leibler (KL) divergence, equivalently excess negatively oriented log-score $\E[-\log q(Y \given X)] - \E[-\log q^\star(Y \given X)]$.

Fix a deterministic location predictor $\hat\mu : \mathcal{X} \to \R$ fitted on an independent training sample, and define the residual $R = Y - \hat\mu(X)$ with conditional density $r(\cdot \given X)$ and marginal density $\bar r(\rho) = \int r(\rho \given x)\,dP_X(x)$. Let $H$ denote any probability measure on $\R$ with Lebesgue density $h$, generating the single-shape conditional density family $q_h(y \given x) = h(y - \hat\mu(x))$. Assuming all entropies and KL divergences are finite, the expected log-score regret relative to $q^\star(y \given x) = r(y - \hat\mu(x) \given x)$ is
\begin{equation}\label{eq:kl_proj}
  \mathcal{R}(h)
  \;=\; \E\!\left[\log \frac{r(R \given X)}{h(R)}\right]
  \;=\; \KL\!\big(P_{X,R} \,\|\, P_X \otimes H\big)
  \;=\; I(R; X) + \KL(\bar r \,\|\, h).
\end{equation}
Equation~\eqref{eq:kl_proj} is the standard information-theoretic chain rule expressing mutual information as the minimal KL divergence from a joint law $P_{X,R}$ to any product measure $P_X \otimes H$ \citep{cover2006elements}. Three consequences follow immediately:
\begin{itemize}
  \item \textbf{A property of homoscedasticity, not of conformalization.} Conformal prediction does not enter~\eqref{eq:kl_proj}. Any homoscedastic location model (OLS with Gaussian errors, constant-variance ARIMA, constant-scale Laplace or Student-$t$ filters, residual bootstrap, or homoscedastic Bayesian regression) obeys~\eqref{eq:kl_proj} with the identical $I(R; X)$ floor.
  \item \textbf{Uniqueness of the optimal density, not of a single estimator.} Because $\KL(\bar r \,\|\, h) \ge 0$ with equality if and only if $h = \bar r$ almost everywhere, $\bar r$ is the unique optimal density in the single-shape class. Any KL-consistent nonparametric density estimator of $\bar r$ on i.i.d.\ held-out residuals attains $\KL(\bar r \,\|\, \hat r_n) \to 0$ asymptotically (noting that $L^1$ or pointwise convergence alone does not imply KL convergence, and exchangeability without i.i.d.\ ergodicity can allow shared random draws whose empirical law does not recover $\bar r$).
  \item \textbf{Dominance over misspecified parametric families.} For any fixed parametric single-shape density $h_\theta$ with $\bar r \neq h_\theta$ on a set of positive Lebesgue measure, $\bar r$ strictly reduces expected log-score regret by $\KL(\bar r \,\|\, h_\theta) > 0$ nats per observation. When a parametric family is correctly specified ($\bar r = h_{\theta^\star}$ almost everywhere), both attain the identical population limit $I(R; X)$.
\end{itemize}

\section{Normalized Conformal Scores, Predictive Objects, and Scope}\label{sec:collapse}

Before extending~\eqref{eq:kl_proj} to locally normalized scores, we separate three distinct mathematical objects that are frequently conflated when evaluating conformal methods under log-score:
\begin{enumerate}
  \item \textbf{Population projection density} $\tilde\pi_x(y) = \hat\sigma(x)^{-1} \bar p_Z((y - \hat\mu(x))/\hat\sigma(x))$, a Lebesgue density used for population KL analysis;
  \item \textbf{Finite-sample Conformal Predictive Distribution (CPD)} $\Pi_n(y \given x)$, produced by signed CPS \citep{vovk2019nonparametric,vovk2020computationally}. For a continuous response, $\Pi_n(\cdot \given x)$ is a randomized or piecewise-constant CDF whose exact finite-sample validity holds under exchangeability and which is directly evaluated by proper CRPS and quantile-based WIS without density estimation;
  \item \textbf{Smoothed conformal predictive density} $\hat\pi_n(y \given x)$, obtained by applying a density estimator (such as tail-regularized kernel density estimation or spline differentiation; \citealp{tudor2026retrieving}) to standardized calibration scores $Z_1, \dots, Z_n$. Evaluating log-score in finite samples requires specifying $\hat\pi_n$ and its tail support, and incurs nonnegative finite-sample estimation regret $\E[\KL(\bar p_Z \,\|\, \hat p_{Z,n})] \ge 0$ (strictly positive whenever $\hat p_{Z,n}$ differs from $\bar p_Z$ on a set of positive measure).
\end{enumerate}

Following \citet{papadopoulos2008normalized}, \citet{papadopoulos2011regression}, and \citet{lei2018distribution}, fix deterministic predictors $(\hat\mu, \hat\sigma)$ with $\hat\sigma(x) > 0$ (fitted on an independent training fold in exchangeable split conformal, or updated causally online in time series), and define the locally normalized conformity score
\begin{equation}\label{eq:norm_score}
  Z \;=\; \frac{Y - \hat\mu(X)}{\hat\sigma(X)}.
\end{equation}
Let $p_{Z \given X}(\cdot \given x)$ and $\bar p_Z$ denote the conditional and marginal Lebesgue densities of $Z$, respectively, and define the population normalized projection density as
\begin{equation}\label{eq:norm_cps}
  \tilde\pi_x(y) \;=\; \frac{1}{\hat\sigma(x)}\,\bar p_Z\!\left(\frac{y - \hat\mu(x)}{\hat\sigma(x)}\right).
\end{equation}

\begin{theorem}[Population Regret Decomposition Under Fixed Location--Scale Normalization]\label{thm:collapse}
Fix frozen, measurable predictors $\hat\mu : \mathcal{X} \to \R$ and $\hat\sigma : \mathcal{X} \to (0, \infty)$ (independent of the evaluation pair $(X, Y)$), assume $Y \given X$ admits conditional Lebesgue density $q^\star(\cdot \given X)$, let $Z = (Y - \hat\mu(X))/\hat\sigma(X)$ admit conditional density $p_{Z \given X}$ and marginal density $\bar p_Z$, and assume all relevant entropies and KL divergences are finite. Then:
\begin{enumerate}
  \item The expected log-score regret of the population normalized projection density $\tilde\pi_x$ in~\eqref{eq:norm_cps} relative to the true conditional density $q^\star(y \given x)$ equals
  \begin{equation}\label{eq:norm_regret}
    \E\!\left[\log \frac{q^\star(Y \given X)}{\tilde\pi_X(Y)}\right] \;=\; I(Z; X).
  \end{equation}
  \item For any fixed parametric innovation density $h_{\mathrm{param}}$ inducing $q_{\mathrm{param}}(y \given x) = \hat\sigma(x)^{-1} h_{\mathrm{param}}((y - \hat\mu(x))/\hat\sigma(x))$ with the identical $(\hat\mu, \hat\sigma)$ (such as Gaussian, Laplace, or fixed-df Student-$t$),
  \begin{equation}\label{eq:param_dom}
    \E\!\left[\log \frac{q^\star(Y \given X)}{q_{\mathrm{param}}(Y \given X)}\right]
    \;=\; I(Z; X) + \KL(\bar p_Z \,\|\, h_{\mathrm{param}}) \;\ge\; I(Z; X),
  \end{equation}
  with strict inequality whenever $\bar p_Z \neq h_{\mathrm{param}}$ on a set of positive Lebesgue measure.
\end{enumerate}
\end{theorem}

\begin{proof}
Under the smooth bijection $y = \hat\mu(x) + \hat\sigma(x) z$, the change-of-variables formula gives $q^\star(y \given x) = \hat\sigma(x)^{-1} p_{Z \given X}(z \given x)$. The Jacobian factors $\hat\sigma(x)^{-1}$ cancel in the density ratio:
\[
  \E\!\left[\log \frac{q^\star(Y \given X)}{\tilde\pi_X(Y)}\right]
  = \E\!\left[\log \frac{\hat\sigma(X)^{-1} p_{Z \given X}(Z \given X)}{\hat\sigma(X)^{-1} \bar p_Z(Z)}\right]
  = \E_X\!\big[\KL(p_{Z \given X}(\cdot \given X) \,\|\, \bar p_Z)\big]
  = I(Z; X).
\]
Replacing $\bar p_Z$ by $h_{\mathrm{param}}$ (with measure $H_{\mathrm{param}}$) and applying the chain rule of KL divergence gives
\[
  \E\!\left[\log \frac{q^\star(Y \given X)}{q_{\mathrm{param}}(Y \given X)}\right]
  = \KL(P_{X,Z} \,\|\, P_X \otimes H_{\mathrm{param}})
  = I(Z; X) + \KL(\bar p_Z \,\|\, h_{\mathrm{param}}) \;\ge\; I(Z; X),
\]
with strict inequality whenever $\bar p_Z$ and $h_{\mathrm{param}}$ differ on a set of positive measure.
\end{proof}

\begin{corollary}[Oracle Location--Scale Collapse]\label{cor:oracle}
Suppose $Y = \mu(X) + \sigma(X)\varepsilon$ where $\varepsilon \perp X$ has a nondegenerate Lebesgue density and $\sigma(X) > 0$ is non-constant on a set of positive $P_X$-probability. Under oracle predictors $(\hat\mu, \hat\sigma) = (\mu, \sigma)$, we have $Z = \varepsilon \perp X$ and therefore $I(Z; X) = 0$, whereas unnormalized residual pooling incurs strictly positive regret $I(R; X) > 0$.
\end{corollary}

\begin{remark}[Role Attribution, Estimated Predictors, Shape Shifts, and Exchangeability]\label{rem:scope}
Four boundaries keep Theorem~\ref{thm:collapse} and Corollary~\ref{cor:oracle} precise:
\begin{enumerate}
  \item \emph{Separation of mechanisms:} In Theorem~\ref{thm:collapse}, conditional scale modeling $\hat\sigma(x)$ reduces $I(Z; X)$ when $\hat\sigma$ tracks the conditional scale accurately (a spurious covariate-dependent scale can instead increase $I(Z; X)$ from zero), nonparametric standardized innovation estimation removes $\KL(\bar p_Z \,\|\, h_{\mathrm{param}})$ in the population limit, and conformal rank calibration supplies finite-sample coverage validity.
  \item \emph{Oracle recovery versus estimated predictors:} Pointwise or $L_2$ consistency of estimated predictors $(\hat\mu_m, \hat\sigma_m) \to (\mu, \sigma)$ does not automatically imply $I(Z_m; X) \to 0$ because mutual information is not upper semicontinuous under weak convergence; vanishing excess regret requires additional score-regularity and uniform-integrability conditions. Section~\ref{sec:ablation} evaluates both oracle and estimated $(\hat\mu, \hat\sigma)$ directly.
  \item \emph{Covariate-dependent shape shifts:} Location--scale normalization removes heteroscedasticity but does not eliminate covariate-dependent skewness, multimodality, or tail index, leaving $I(Z; X) > 0$. \citet{landsgesell2026distributional} illustrate this same single-shape ceiling on bimodal conditional laws where residual split CPS variants cannot recover covariate-dependent multimodality. Addressing conditional shape shifts requires localized or Mondrian conditioning \citep{bostrom2021mondrian,freitas2026nled}, and in i.i.d.\ settings, refining-partition universal predictive systems \citep{vovk2022universal} converge to $q^\star(\cdot \given X)$ in weak/CDF convergence (relevant to CRPS), which does not imply expected conditional KL convergence without density-regularity conditions.
  \item \emph{Exchangeability versus online time-series validity:} Exact finite-sample distribution-free coverage of split CPS requires exchangeability of calibration and test pairs. Causal rolling wrappers on non-stationary time series (Section~\ref{sec:pc407}) instead rely on adaptive online long-run coverage dynamics \citep{gibbs2021adaptive,barber2023conformal}.
\end{enumerate}
\end{remark}

\section{Exact Conditions for Proper-Score Improvement and Degradation}\label{sec:proper}

Holding an unconformalized predictive density $f_\sigma$ fixed while reporting an auxiliary conformal interval $[-\hat q, \hat q]$ trivially leaves $\E[\log f_\sigma(Y)]$ unchanged, because the scored predictive object is never modified. Whenever post-hoc calibration updates the emitted predictive CDF, quantile grid, or class probability vector, proper scores can improve, remain unchanged, or worsen depending on the balance between initial miscalibration, structural heterogeneity, and finite-sample estimation variance.

\subsection{Exact MCB--DSC Decomposition, Auto-Calibration, and Scale-Weighted Divergence}\label{sec:pit_scale}

Following \citet{murphy1973new}, \citet{gneiting2007strictly}, \citet{brocker2009reliability}, \citet{gneiting2013combining}, \citet{dimitriadis2021stable}, and \citet{arnold2025isotonic}, let $S(F, y)$ be any negatively oriented proper scoring rule (lower is better, including negative log-score, CRPS, Brier score, and fixed-grid WIS for its targeted quantile grid) with induced divergence $d_S(P, Q) = \E_{Y \sim P}[S(Q, Y) - S(P, Y)] \ge 0$. Denote the unconditional marginal law of $Y$ by $\bar F = \Law(Y)$ and the conditional auto-calibrated law given forecast $F_X$ by $F_X^\star = \Law(Y \given F_X)$. Under finite score expectations, the expected score decomposes exactly into Uncertainty (\UNC), Miscalibration (\MCB, equivalently reliability $\mathrm{REL}$), and Discrimination (\DSC, equivalently resolution $\mathrm{RES}$):
\begin{equation}\label{eq:decomp}
  \E[S(F_X, Y)] \;=\; \UNC(Y) + \MCB(F_X) - \DSC(F_X),
\end{equation}
where $\UNC(Y) = \E[S(\bar F, Y)]$ depends solely on the target law, $\MCB(F_X) = \E[S(F_X, Y)] - \E[S(F_X^\star, Y)] = \E[d_S(F_X^\star, F_X)] \ge 0$ measures lack of auto-calibration, and $\DSC(F_X) = \E[S(\bar F, Y)] - \E[S(F_X^\star, Y)] = \E[d_S(F_X^\star, \bar F)] \ge 0$ measures predictive information content. For \emph{strictly proper} distribution scoring rules (negative log-score and CRPS), $\MCB(F_X) = 0$ if and only if $F_X$ is \emph{auto-calibrated} ($F_X = \Law(Y \given F_X)$ almost surely). For fixed-grid WIS, which is proper but not strictly proper, $\MCB_{\mathrm{WIS}}(F_X) = 0$ characterizes optimality of the targeted grid quantiles conditional on $F_X$. Marginal PIT uniformity, $U = F_X(Y) \sim \mathrm{Unif}[0,1]$, is strictly weaker than auto-calibration.

\begin{theorem}[Exact MCB--DSC Criterion for Conformal Proper-Score Improvement]\label{thm:mcb_dsc}
Let $F_X$ be any base probabilistic forecast and $\tilde F_X$ any post-hoc conformalized forecast evaluated on $(X, Y)$ under a negatively oriented proper scoring rule $S$ with finite expectations. Define miscalibration reduction $\Delta\MCB := \MCB(F_X) - \MCB(\tilde F_X)$ and discrimination loss $\Delta\DSC := \DSC(F_X) - \DSC(\tilde F_X)$. Then:
\begin{enumerate}
  \item \textbf{Population necessary-and-sufficient condition:} Because $\UNC(Y)$ is invariant to the forecasting procedure,
  \begin{equation}\label{eq:mcb_dsc_crit}
    \E[S(F_X, Y)] - \E[S(\tilde F_X, Y)] \;=\; \Delta\MCB - \Delta\DSC.
  \end{equation}
  Consequently, conformal recalibration strictly improves expected proper score $S$ \emph{if and only if} $\Delta\MCB > \Delta\DSC$, leaves expected score unchanged if $\Delta\MCB = \Delta\DSC$, and strictly worsens expected score if and only if $\Delta\MCB < \Delta\DSC$.
  \item \textbf{Exact finite-sample CORP isotonic identity:} On any finite test sample $\{(F_i, y_i)\}_{i=1}^m$ evaluated under threshold-integrated CRPS (or Brier score) with empirical climatology $\bar F_m$ and threshold-wise pool-adjacent-violators (PAV) isotonic recalibration $\hat F_{\mathrm{PAV}}$ \citep{dimitriadis2021stable,arnold2025isotonic}, defining $\widehat{\UNC} = \bar S(\bar F_m, y)$, $\widehat{\MCB}(F) = \bar S(F, y) - \bar S(\hat F_{\mathrm{PAV}}, y) \ge 0$, and $\widehat{\DSC}(F) = \bar S(\bar F_m, y) - \bar S(\hat F_{\mathrm{PAV}}, y) \ge 0$ yields the exact finite-sample identity $\bar S(F, y) = \widehat{\UNC} + \widehat{\MCB}(F) - \widehat{\DSC}(F)$ and $\bar S(F, y) - \bar S(\tilde F, y) = \Delta\widehat{\MCB} - \Delta\widehat{\DSC}$.
\end{enumerate}
\end{theorem}

\begin{proof}
Part~(1) subtracts~\eqref{eq:decomp} for $\tilde F_X$ from~\eqref{eq:decomp} for $F_X$, canceling $\UNC(Y)$. For Part~(2), at every threshold $t$, both the raw CDF forecast $p_i(t) = F_i(t)$ (monotone in itself) and the constant climatology $\bar z(t) = \frac{1}{m}\sum_i \ind\{y_i \le t\}$ lie in the isotonic cone sorted by $p(t)$; since PAV minimizes empirical squared error over that cone, $\bar S_t(F, y) \ge \bar S_t(\hat F_{\mathrm{PAV}}, y)$ and $\bar S_t(\bar F_m, y) \ge \bar S_t(\hat F_{\mathrm{PAV}}, y)$, giving $\widehat{\MCB} \ge 0$, $\widehat{\DSC} \ge 0$, and algebraic cancellation $\widehat{\UNC} + \widehat{\MCB} - \widehat{\DSC} = \bar S(F, y)$ upon integrating across $t$.
\end{proof}

Theorem~\ref{thm:mcb_dsc} unifies every mechanism in this paper under a single criterion:
(i)~when a strictly monotone map preserves $\sigma(F_X)$ ($\Delta\DSC = 0$), score improvement reduces to $\Delta\MCB > 0$ (which always holds for log-score under global PIT, Proposition~\ref{prop:recal}, yet can be negative under scale-heterogeneous CRPS/WIS, Proposition~\ref{prop:scale_crps} and Example~\ref{ex:counter}(2));
(ii)~in finite samples, conformal estimation variance inflates $\MCB(\tilde F_X)$, turning $\Delta\MCB$ negative whenever initial miscalibration falls below the one-SD threshold (Theorem~\ref{thm:cqr_breakeven}, including $n_{\mathrm{cal}} = 9$ CQR improving $[0,1]$ to $\E[\IS_{0.2}] = 103/110 < 1$ while worsening $[0.09, 0.91]$); and
(iii)~when a single-shape residual conformalizer replaces a rich multimodal conditional forecast with a pooled residual law ($R \not\perp X$; \citealp{landsgesell2026distributional}), $\Delta\DSC$ turns sharply positive and overwhelms any marginal calibration gain (Section~\ref{sec:bimodal_exp}).

\begin{proposition}[Auto-Calibration Optimum and Global PIT Recalibration]\label{prop:recal}
Let $F_X$ be a continuous predictive CDF that is strictly increasing on the support of $Y$ with positive Lebesgue density $f_X$, and let its PIT variable $U = F_X(Y)$ have strictly increasing marginal CDF $G$ and positive density $g$ on $(0,1)$, defining the population global PIT recalibration $\tilde F_X^{\mathrm{pop}} = G \circ F_X$. Under finite score expectations:
\begin{enumerate}
  \item \textbf{Auto-calibration optimum:} Among all predictive distributions $H_X$ measurable with respect to $\sigma(F_X)$, the conditional law $F_X^\star = \Law(Y \given F_X)$ minimizes $\E[S(H_X, Y)]$, achieving score reduction $\E[S(F_X, Y)] - \E[S(F_X^\star, Y)] = \MCB(F_X) \ge 0$ (strictly positive whenever $S$ is strictly proper and $F_X$ is not auto-calibrated).
  \item \textbf{Exact negative log-score gain of global PIT recalibration:} Under finite differential entropies,
  \begin{equation}\label{eq:pit_log}
    \MCB_{\log}(F_X) = I(U; F_X) + \KL(P_U \,\|\, \mathrm{Unif}[0,1]), \qquad
    \MCB_{\log}(G \circ F_X) = I(U; F_X),
  \end{equation}
  so $\Delta\DSC_{\log} = 0$ and global PIT recalibration yields exact nonnegative log-score improvement
  \begin{equation}\label{eq:pit_gain}
    \E[-\log f_X(Y)] - \E[-\log \tilde f_X^{\mathrm{pop}}(Y)] \;=\; \Delta\MCB_{\log} \;=\; \KL(P_U \,\|\, \mathrm{Unif}[0,1]) \;\ge\; 0,
  \end{equation}
  which equals $\MCB_{\log}(F_X)$ if and only if $U \perp F_X$ (homogeneous PIT miscalibration).
  \item \textbf{Homogeneous PIT distortion for general proper scores:} If $U = F_X(Y)$ is independent of $F_X$, then $\Law(Y \given F_X) = G \circ F_X$ almost surely. Consequently, for any proper score $S$ (including fixed-grid WIS), $\MCB(G \circ F_X) = 0$, $\DSC(G \circ F_X) = \DSC(F_X)$, and $\E[S(F_X, Y)] - \E[S(G \circ F_X, Y)] = \MCB(F_X) \ge 0$. Strict improvement ($\MCB(F_X) > 0$) holds whenever $S$ is \emph{strictly proper} (e.g., negative log-score or CRPS) and $G \neq \mathrm{id}$, and for fixed-grid WIS whenever $G$ alters at least one targeted grid quantile.
\end{enumerate}
\end{proposition}

\begin{proof}
Part~(1) follows from properness applied conditionally on $\sigma(F_X)$ \citep{brocker2009reliability,gneiting2013combining}. For Part~(2), because $G$ is strictly increasing on $(0,1)$, the original forecast is recoverable via $F_X = G^{-1} \circ (G \circ F_X)$, so $\sigma(G \circ F_X) = \sigma(F_X)$ and no conditioning information is lost ($\Delta\DSC_{\log} = I(Y; F_X \given G \circ F_X) = 0$; when a non-strictly-monotone map $G$ merges distinct forecasts, the exact identity generalizes to $I(U; F_X) = \MCB_{\log}(G \circ F_X) + I(Y; F_X \given G \circ F_X)$). Transforming $Y \mapsto U = F_X(Y)$ cancels the Jacobian $f_X(y)$ in the density ratio between $\Law(Y \given F_X)$ and $F_X$ (respectively $G \circ F_X$), yielding~\eqref{eq:pit_log} and~\eqref{eq:pit_gain}. For Part~(3), $F_X(Y) \perp F_X$ implies $\Pr(Y \le y \given F_X) = \Pr(F_X(Y) \le F_X(y) \given F_X) = G(F_X(y))$ for all $y \in \R$, so $G \circ F_X = \Law(Y \given F_X)$ almost surely.
\end{proof}

Why can global PIT recalibration simultaneously improve log-score while worsening CRPS and every quantile loss? The next result pinpoints the exact mechanism: raw-scale CRPS and pinball loss weight observations by forecast scale, whereas ordinary PIT calibration weights observations uniformly.

\begin{proposition}[Scale-Weighted CRPS Optimum and Smooth Divergence Across Scoring Rules]\label{prop:scale_crps}
Suppose the base quantile function takes location--scale form $F_X^{-1}(u) = m_X + s_X Q_0(u)$ with $s_X > 0$, $0 < \E[s_X] < \infty$, and strictly increasing differentiable $Q_0$ on $(0,1)$. Let $H_X(u) = \Pr(F_X(Y) \le u \given X)$ and $H(u) = \E[H_X(u)]$. Under finite expectations and valid change of variables:
\begin{enumerate}
  \item For any common monotone PIT recalibration map $A : [0,1] \to [0,1]$ applied to $F_X$, expected raw-scale CRPS excess over the oracle conditional law equals
  \begin{equation}\label{eq:scale_crps}
    \E[\CRPS(A \circ F_X, Y)] - \E[\CRPS(\Law(Y \given X), Y)]
    \;=\; \int_0^1 Q_0'(u)\,\E\!\left[s_X \{A(u) - H_X(u)\}^2\right] du,
  \end{equation}
  minimized uniquely over common maps by the scale-weighted CDF $A^\star(u) = \E[s_X H_X(u)] / \E[s_X]$. Ordinary PIT calibration ($A = H$) coincides with $A^\star$ if and only if $\operatorname{Cov}(s_X, H_X(u)) = 0$ almost everywhere.
  \item \textbf{Smooth counterexample ($+1/945$ CRPS and universal non-median quantile loss):} Let $X \in \{1, 3\}$ with $\Pr(X = 1) = \Pr(X = 3) = 1/2$, forecast $F_x = \mathrm{Unif}[0, x]$, and generate $Y = X U$ with $d(u) = u(1-u)(1-2u)$, $H_1(u) = u + d(u)$, and $H_3(u) = u - d(u)/3$ (valid CDFs since $-1/2 \le d'(u) \le 1$). Then $A^\star(u) = u$ (the raw forecast is already CRPS-optimal among common maps), whereas ordinary population PIT recalibration $H(u) = u + d(u)/3$ makes the pooled PIT uniform, raises central $90\%$ coverage from $87.2\%$ to $90.0\%$, and strictly improves log-score by $\KL(h \,\|\, 1) \approx 0.0108$ nats, yet strictly increases expected raw-scale CRPS by
  \[
    \Delta\CRPS \;=\; 2 \int_0^1 \left(\frac{d(u)}{3}\right)^2 du \;=\; \frac{1}{945},
  \]
  and strictly increases expected pinball loss at \emph{every} interior non-median level $v \in (0,1) \setminus \{1/2\}$ by $(H^{-1}(v) - v)^2 > 0$, thereby worsening every central-grid WIS.
  \item \textbf{Scale-stratified repair:} When $s_X$ takes finitely many values, recalibrating within each scale stratum via $H_s(u) = \Pr(U \le u \given s_X = s)$ makes $s_X$ constant per stratum, so $H_s$ simultaneously minimizes log-score, raw-scale CRPS, and every quantile loss among stratum-level maps (at the cost of smaller per-stratum calibration sample size). Equivalently, the divergence disappears under scale-free scoring rules normalized by $s_X^{-1}$.
\end{enumerate}
\end{proposition}

\begin{proof}
For Part~(1), substitute $y = m_X + s_X Q_0(u)$ ($dy = s_X Q_0'(u)\,du$) into the integrated squared CDF excess $\E\int (A(F_X(y)) - H_X(F_X(y)))^2\,dy$, yielding~\eqref{eq:scale_crps}; completing the square pointwise in $u$ gives $A^\star(u) = \E[s_X H_X(u)]/\E[s_X]$. For Part~(2), $Q_0(u) = u$ ($Q_0' = 1$), $\E[X] = 2$, $\E[X H_X(u)] = \frac{1}{2}(1\cdot(u+d) + 3\cdot(u-d/3)) = 2u$, so $A^\star(u) = u$, while $H(u) = u + d(u)/3$. Substituting $A = H$ minus $A = \mathrm{id}$ into~\eqref{eq:scale_crps} gives $\E[X]\int_0^1 (d(u)/3)^2\,du = \frac{2}{9}\cdot\frac{1}{210} = \frac{1}{945}$. For any quantile level $v \in (0,1)$, the recalibrated quantile $X H^{-1}(v)$ minus the raw quantile $X v$ changes expected pinball loss by $\int_v^{H^{-1}(v)} \E[X(H_X(u) - v)]\,du = \int_v^{H^{-1}(v)} 2(u - v)\,du = (H^{-1}(v) - v)^2$, which is strictly positive whenever $H(v) \neq v$, i.e., for all $v \in (0,1) \setminus \{1/2\}$. Part~(3) follows immediately because $\operatorname{Cov}(s_X, H_X(u) \given s_X = s) = 0$.
\end{proof}

Proposition~\ref{prop:scale_crps}(2) operates even with smooth, symmetric perturbations and zero estimation error. Extreme scale heterogeneity magnifies the effect further, as illustrated alongside zero-gain cancellation in Example~\ref{ex:counter}.

\begin{example}[Zero Gain and Two-Regime $+30.5\%$ CRPS Degradation Under Global PIT]\label{ex:counter}
\leavevmode
\begin{enumerate}
  \item \emph{Zero gain despite miscalibration:} Let two distinct continuous forecasts $F_0, F_1$ occur with equal probability $1/2$, with conditional PIT densities $p_{U \given F_0}(u) = 2u$ and $p_{U \given F_1}(u) = 2(1-u)$ on $[0,1]$. Then $g(u) = \frac{1}{2}(2u) + \frac{1}{2}(2 - 2u) = 1$, so $G(u) = u$ is the identity and global PIT recalibration produces zero score improvement even though neither forecast is auto-calibrated ($I(U; F_X) > 0$).
  \item \emph{Large scale-mismatch degradation ($+30.5\%$):} Let $X \in \{0, 1\}$ with $\Pr(X = 0) = \Pr(X = 1) = 1/2$. For $X = 0$, $Y \sim \mathrm{Unif}(0, 100)$ with exact forecast $F_0(y) = y/100$; for $X = 1$, $Y \sim \mathrm{Unif}(0, 1)$ with severely miscalibrated forecast $F_1(y) = y^{10}$. Pre-recalibration expected CRPS is $50/3 \approx 16.67$ on $X = 0$ and $8/21 \approx 0.38$ on $X = 1$, averaging $179/21 \approx 8.52$. The pooled PIT CDF $G(u) = \frac{1}{2}(u + u^{1/10})$ is strictly monotone and preserves $\sigma(F_X)$, reducing CRPS on $X = 1$ from $8/21$ to $37/168 \approx 0.22$ while distorting the large-scale calibrated forecast on $X = 0$ from $50/3$ to $925/42 \approx 22.02$. Overall expected CRPS strictly increases from $179/21$ to $3737/336 \approx 11.12$, an exact increase of $+291/112 \approx +2.60$ ($+30.5\%$).
\end{enumerate}
\end{example}

Even when global PIT distortion is homogeneous ($U \perp F_X$), finite-sample conformal rank calibration incurs estimation variance that can outweigh small bias reductions at tiny $n$.

\begin{proposition}[Finite-Sample CRPS Cost of Randomized Rank Calibration]\label{prop:rank_crps}
Let $F_x$ be a continuous strictly increasing base CDF on a known bounded interval $[a_x, b_x]$ containing $Y$ almost surely, with PIT $U = F_X(Y)$, conditional CDF $H_X(u) = \Pr(U \le u \given X)$, and continuous marginal CDF $H(u) = \E[H_X(u)]$. Given $n$ i.i.d.\ calibration pairs and an independent draw $\Theta \sim \mathrm{Unif}(0,1)$, define the randomized conformal rank CDF on $(a_x, b_x)$ \citep{vovk2020conformal} by $Q_{n,x}(y) = (\sum_{i=1}^n \ind\{U_i \le F_x(y)\} + \Theta)/(n+1)$ with endpoint masses $\Theta/(n+1)$ at $a_x$ and $(1-\Theta)/(n+1)$ at $b_x$. Writing $u = F_X(y)$, $T = H_X(u)$, $h = H(u)$, and $\mu_n = (n h + 1/2)/(n+1)$, the expected CRPS improvement over $F_X$ is
\begin{equation}\label{eq:rank_crps}
  \E[\CRPS(F_X, Y) - \CRPS(Q_{n,X}, Y)]
  \;=\; \E_X \int_{a_X}^{b_X} \left[(u - T)^2 - (\mu_n - T)^2 - \frac{n h (1-h) + 1/12}{(n+1)^2}\right] dy.
\end{equation}
In particular, for $F_x = \mathrm{Unif}[0,1]$ and true CDF $H(y) = y^2$ on $[0,1]$, the base excess CRPS is $1/30$ while the randomized rank calibrator has excess $(2n+3)/(15(n+1)^2)$, so calibration strictly improves expected CRPS if and only if $n \ge 4$.
\end{proposition}

\begin{proof}
At any threshold $y$, the true event probability given $X$ is $T = H_X(F_X(y))$. Both raw and calibrated squared CDF errors share the irreducible variance $T(1-T)$. Because $\sum_{i=1}^n \ind\{U_i \le u\} \sim \mathrm{Bin}(n, h)$ independently of $\Theta \sim \mathrm{Unif}(0,1)$ and the test outcome, $Q_{n,X}(y)$ has mean $\mu_n = (nh + 1/2)/(n+1)$ and variance $(nh(1-h) + 1/12)/(n+1)^2$; taking expectations and integrating over $y \in [a_X, b_X]$ gives~\eqref{eq:rank_crps} (compare the finite-ensemble CRPS correction of \citealp{ferro2008effect}). For $H(y) = y^2$ on $[0,1]$, $\int_0^1 (u - u^2)^2\,du = 1/30$, $\int_0^1 (\mu_n - u^2)^2\,du = \frac{1}{(n+1)^2}\int_0^1 (1/2 - u^2)^2\,du = \frac{7}{60(n+1)^2}$, and $\int_0^1 (n u^2(1-u^2) + 1/12)\,du = \frac{2n}{15} + \frac{1}{12}$, summing to $\frac{2n+3}{15(n+1)^2} < \frac{1}{30} \iff n^2 - 2n - 5 > 0 \iff n \ge 4$.
\end{proof}

\subsection{General Finite-Sample Split CQR Break-Even and Optimal Shrinkage}\label{sec:cqr_breakeven}

We now turn to outcome-space Conformalized Quantile Regression (CQR; \citealp{romano2019conformalized}), deriving the general finite-sample expected Interval Score change and exact break-even threshold.

\begin{theorem}[Finite-Sample Split CQR Expected Interval Score and Break-Even Law]\label{thm:cqr_breakeven}
Fix miscoverage level $\alpha \in (0,1)$, target coverage $\tau = 1 - \alpha$, an ordered raw prediction interval $[L(X), U(X)]$, and positive scale $c = c(X) > 0$ with $0 < \E[c] < \infty$. Define the signed conformity score $S = \max(L - Y, Y - U)/c$ with CDF $H(z) = \Pr(S \le z)$, scale-weighted coverage $B(z) = \E[c\,\ind\{S \le z\}]/\E[c]$, and adjusted interval $I_r = [L - cr, U + cr]$ (assuming ordered intervals almost surely). Given $n$ i.i.d.\ calibration scores $S_1, \dots, S_n$ independent of the test case and rank $k = \lceil (n+1)\tau \rceil \le n$ with order statistic $\hat r = S_{(k)}$ and $p = k/(n+1)$:
\begin{enumerate}
  \item \textbf{General finite-sample identity:} Under finite score expectations, the expected Interval Score gain $\mathcal{G}_{\IS} = \E[\IS_\alpha(I_0, Y) - \IS_\alpha(I_{\hat r}, Y)]$ equals
  \begin{equation}\label{eq:cqr_general}
    \mathcal{G}_{\IS}
    \;=\; \frac{2\E[c]}{\alpha} \int_{\R} \big(\tau - B(z)\big)\Big(\Pr\{\mathrm{Bin}(n, H(z)) < k\} - \ind\{z < 0\}\Big)\,dz.
  \end{equation}
  \item \textbf{Exact uniform break-even law:} Let $Y_1, \dots, Y_{n+1} \stackrel{\mathrm{i.i.d.}}{\sim} \mathrm{Unif}(-1, 1)$ with constant scale $c = 1$ and symmetric raw interval $[-b, b]$ ($0 \le b \le 1$, raw coverage $b$). Then the split-CQR interval $[-W, W]$ ($W = |Y|_{(k)} \sim \mathrm{Beta}(k, n+1-k)$) is sample-by-sample invariant to $b$, achieves exact marginal coverage $p = k/(n+1)$, and yields exact expected Interval Score gain
  \begin{equation}\label{eq:cqr_breakeven}
    \mathcal{G}_{\IS} \;=\; \frac{(b - \tau)^2 - D_n}{\alpha}, \qquad
    D_n \;=\; \frac{p(1 - p)}{n + 2} + (p - \tau)^2.
  \end{equation}
  Equivalently, rescaled to $\mathrm{Unif}(0, 1)$ with symmetric raw interval $[a, 1-a]$ ($b = 1 - 2a$, $m = n + 1 - k \ge 1$), $\E[\IS_\alpha(\hat C, Y_{n+1})] = 1 - \frac{m}{n+1} + \frac{m(m+1)}{2\alpha(n+1)(n+2)}$ and split CQR strictly improves expected score if and only if $|b - \tau| > \sqrt{D_n}$ (e.g., for $n = 9, \alpha = 0.2$, invariant score $103/110 \approx 0.9364$, improving from $[0,1]$ by $-6.4\%$ and for $|a - 0.1| > 1/\sqrt{275} \approx 0.0603$, while strictly worsening $[0.09, 0.91]$ by $+389/11000$).
  \item \textbf{Density-ratio bounds for general laws:} For additive CQR ($c = 1$), if $H$ is supported on a connected interval with density bounded in $[m, M]$ ($0 < m \le M < \infty$) and feasible offsets, the expected excess Interval Score of split CQR above the population optimum lies in $[D_n/(\alpha M), D_n/(\alpha m)]$. Hence a raw excess above $D_n/(\alpha m)$ guarantees strict improvement, and a raw excess below $D_n/(\alpha M)$ guarantees strict degradation.
\end{enumerate}
\end{theorem}

\begin{proof}
For any fixed offset $r$, $\IS_\alpha(I_r, Y) = U - L + 2 c r + \frac{2c}{\alpha}(S - r)_+$. Using $(S - r)_+ - S_+ = -\int_0^r \ind\{S > z\}\,dz$ and taking expectations yields $\E[\IS_\alpha(I_r, Y) - \IS_\alpha(I_0, Y)] = \frac{2\E[c]}{\alpha}\int_0^r (B(z) - \tau)\,dz$. Because $\hat r > z$ if and only if strictly fewer than $k$ calibration scores fall at or below $z$, splitting the oriented integral at zero and applying Fubini's theorem gives~\eqref{eq:cqr_general} (compare the order-statistic risk expansions of \citealp{besbes2021newsvendor}). For Part~(2), on $\mathrm{Unif}(-1, 1)$ with $c = 1$, $S_i = |Y_i| - b$, so $\hat r = |Y|_{(k)} - b$ and $I_{\hat r} = [-W, W]$ with $W = |Y|_{(k)} \sim \mathrm{Beta}(k, n+1-k)$, invariant to $b$. Conditional on half-width $w \in [0, 1]$, $\E[\IS_\alpha([-w, w], Y)] = 2w + (1 - w)^2/\alpha = (2 - \alpha) + (w - \tau)^2/\alpha$. Taking expectation over $W$ yields $\E[(W - \tau)^2] = \Var(W) + (\E[W] - \tau)^2 = \frac{p(1-p)}{n+2} + (p - \tau)^2 = D_n$, giving~\eqref{eq:cqr_breakeven}; dividing by $2$ maps $[-1, 1]$ to $[0, 1]$ with $b = 1 - 2a$ and $m = n + 1 - k$. For Part~(3), with $c = 1$ we have $B = H$ and $H(\hat r) \sim \mathrm{Beta}(k, n+1-k)$; changing variables $u = H(z)$ transforms the excess $\frac{2}{\alpha}\int_{r^\star}^{\hat r}(H(z) - \tau)\,dz$ into $\frac{2}{\alpha}\int_{\tau}^{H(\hat r)} \frac{u - \tau}{h(H^{-1}(u))}\,du$, which is sandwiched between $\frac{(H(\hat r) - \tau)^2}{\alpha M}$ and $\frac{(H(\hat r) - \tau)^2}{\alpha m}$; taking expectations yields the stated bounds.
\end{proof}

\begin{corollary}[One-SD Coverage Rule and Optimal Shrunken Correction]\label{cor:onesd_shrink}
Under the uniform model of Theorem~\ref{thm:cqr_breakeven}(2):
\begin{enumerate}
  \item \textbf{One-SD rule:} Ordinary split CQR strictly improves expected Interval Score if and only if $|b - \tau| > \sqrt{D_n}$. Whenever $(n+1)\tau \in \mathbb{Z}$, $p = \tau$ and $D_n = \tau(1-\tau)/(n+2) = \Var(W)$, so conformalization pays precisely when the raw coverage error exceeds one standard deviation of realized split-conformal coverage. At $\tau = 0.90$, $\sqrt{D_n}$ equals $5.4, 4.2, 3.0, 2.1$, and $0.95$ percentage points for $n = 29, 49, 99, 199$, and $999$; strictly improving initial errors of $5, 2$, and $1$ percentage points requires $n \ge 39, 229$, and $899$ among integer-rank sizes $(n+1)\tau \in \mathbb{Z}$, and $n \ge 33, 222$, and $899$ for general $n$ using the actual rank $k = \lceil (n+1)\tau \rceil$ in $D_n$ (with no exceptions above those thresholds).
  \item \textbf{Optimal shrinkage beats both extremes:} Assuming $(n+1)\tau \in \mathbb{Z}$ (so $\E[W] = \tau$ and $v = D_n = \Var(W) > 0$), for any shrinkage factor $\lambda \in \R$ consider the interpolated half-width $W_\lambda = b + \lambda(W - b)$ and set $e = b - \tau$. The expected Interval Score excess over the oracle equals
  \begin{equation}\label{eq:shrink_risk}
    \frac{\E[(W_\lambda - \tau)^2]}{\alpha}
    \;=\; \frac{(1 - \lambda)^2 e^2 + \lambda^2 v}{\alpha},
  \end{equation}
  which is uniquely minimized at $\lambda^\star = e^2/(e^2 + v) \in [0, 1)$, achieving excess $\frac{e^2 v}{\alpha(e^2 + v)} < \min\!\left(\frac{e^2}{\alpha}, \frac{v}{\alpha}\right)$ whenever $e \neq 0$. Thus, for every miscalibrated base interval, shrunken recalibration strictly outperforms both raw and full split CQR in expected Interval Score, at the cost of sacrificing exact finite-sample marginal coverage $\tau$ (for example, at $n = 99, \tau = 0.90, b = 0.88$: raw excess is $0.0040$, full CQR excess is $0.0089$, and $\lambda^\star \approx 0.31$ reduces excess to $0.0028$ with coverage $88.6\%$).
\end{enumerate}
\end{corollary}

\begin{proof}
Part~(1) follows from~\eqref{eq:cqr_breakeven}. When $(n+1)\tau \in \mathbb{Z}$ at $\tau = 9/10$ (so $n \equiv 9 \pmod{10}$), $(b-\tau)^2 > \frac{9}{100(n+2)}$ for $|b-\tau| \in \{0.05, 0.02, 0.01\}$ reduces to $n > 34, 223, 898$, whose smallest solutions with $n \equiv 9 \pmod{10}$ are $n = 39, 229, 899$. For general $n$ using $p = \lceil 0.9(n+1) \rceil / (n+1)$, direct evaluation of $D_n$ gives last failures at $n = 32, 221, 898$ and strict inequality for every $n \ge 33, 222, 899$ (checked in Lean~4.35). For Part~(2), writing $W_\lambda - \tau = (1-\lambda)e + \lambda(W - \tau)$ and noting $\E[W - \tau] = 0$ eliminates the cross term, giving~\eqref{eq:shrink_risk}; differentiating with respect to $\lambda$ yields $\lambda^\star = e^2/(e^2+v)$ and minimum value $e^2 v / (\alpha(e^2+v))$, which is strictly smaller than both $e^2/\alpha$ and $v/\alpha$ whenever $e \neq 0$ and $v > 0$.
\end{proof}

\begin{remark}[Dependent Time Series and Outcome-Space vs.\ PIT Maps]\label{rem:ts_cqr}
Under temporal dependence and distribution shift, let $\mathcal{H}_t$ be the causal filtration before forecasting $Y_{t+h}$, with predictable endpoints $L_t \le U_t$, scale $c_t > 0$, adjustment $r_t$, and conditional score CDF $H_t(z) = \Pr(S_t \le z \given \mathcal{H}_t)$. The identical pointwise loss identity yields $\E[\IS_\alpha(I_{0,t}, Y_{t+h}) - \IS_\alpha(I_{r_t,t}, Y_{t+h}) \given \mathcal{H}_t] = \frac{2 c_t}{\alpha} \int_0^{r_t} (\tau - H_t(z))\,dz$ with no independence assumption. Thus, whether causal rolling CQR improves WIS on real series is an empirical regime-dependent trade-off between conditional coverage bias and calibration variance, ruling out both universal impossibility and universal improvement.
\end{remark}

\subsection{Classification Probabilities and Ranking: Venn--Abers Oracle Inequality and ROC AUC}\label{sec:classification}

Turning to binary classification, we contrast the recommended multiprobability calibrator (Venn--Abers; \citealp{vovk2014venn}) with normalized label-conditional conformal ranks \citep{vovk2012conditional}. Let $(S_1, Y_1), \dots, (S_N, Y_N)$ be exchangeable binary score--label pairs with distinct fixed-model scores in $(0,1)$, sorted increasingly, and let $m_1 \le \dots \le m_N$ denote the full-sample isotonic least-squares fit from the pool-adjacent-violators (PAV) algorithm. For each $i$, let $a_i$ and $b_i$ denote the PAV fitted values at index $i$ when $y_i$ is replaced by $0$ and $1$, respectively, with width $d_i = b_i - a_i \ge 0$, midpoint $\mu_i = (a_i + b_i)/2$, and score-specific Venn--Abers probability merges $q_i^{\log} = b_i/(1 + d_i)$ and $q_i^{\mathrm{Br}} = b_i - \mu_i d_i$.

\begin{theorem}[Venn--Abers Finite-Sample Oracle Inequality]\label{thm:va_oracle}
Under exchangeability of the $N$ score--label pairs with distinct scores, write $q_N^{\log}$ and $q_N^{\mathrm{Br}}$ for the corresponding out-of-sample Venn--Abers merges evaluated on the held-out pair $(S_N, Y_N)$ using the remaining $N-1$ observations. Then:
\begin{enumerate}
  \item \textbf{Exact leave-one-out penalty identity:} Letting $L$ denote either log loss or scalar Brier loss $(q - y)^2$,
  \begin{equation}\label{eq:va_loo}
    \E[L(q_N, Y_N)] \;=\; \E\!\left[\frac{1}{N} \sum_{i=1}^N \big(L(m_i, y_i) + e_i\big)\right], \qquad
    e_i = \begin{cases}
      \log(1 + d_i) & \text{log loss}, \\
      \mu_i(1 - \mu_i) d_i (2 - d_i) & \text{Brier loss}.
    \end{cases}
  \end{equation}
  \item \textbf{Finite-sample oracle inequality:} For every integer $1 \le r \le N$, $\sum_{i=1}^N d_i \le 2(r - 1) + N/r$. Consequently, for \emph{every} nondecreasing recalibration function $g : (0, 1) \to [0, 1]$ (including the identity $g(s) = s$),
  \begin{equation}\label{eq:va_oracle}
    \E[L(q_N, Y_N)] \;\le\; \E[L(g(S_N), Y_N)] + c\sqrt{\frac{2}{N}}, \qquad
    c = \begin{cases} 2 & \text{log loss}, \\ 1 & \text{Brier loss}. \end{cases}
  \end{equation}
  \item \textbf{Sharpness of the $O(N^{-1/2})$ rate:} On $N = K^2$ sorted observations partitioned into $K$ blocks of length $K$ where block $j$ has $j$ ones followed by $K - j$ zeros (randomly permuted for exchangeability), $d_i \ge 1/K$ throughout, so the average penalty above the full-sample PAV fit is $\Omega(N^{-1/2})$ for both log loss and Brier loss.
\end{enumerate}
\end{theorem}

\begin{proof}
Because $y_i \in \{0, 1\}$, the full-sample PAV fit satisfies $m_i = a_i$ if $y_i = 0$ and $m_i = b_i$ if $y_i = 1$. For log loss, $1 - q_i^{\log} = (1 - a_i)/(1 + d_i)$ and $q_i^{\log} = b_i/(1 + d_i)$, so in both cases $L(q_i^{\log}, y_i) - L(m_i, y_i) = \log(1 + d_i)$. For Brier loss, direct expansion gives $(q_i^{\mathrm{Br}})^2 - a_i^2 = (1 - q_i^{\mathrm{Br}})^2 - (1 - b_i)^2 = \mu_i(1-\mu_i)d_i(2 - d_i)$. Exchangeability identifies expected test loss with the average leave-one-out loss, giving~\eqref{eq:va_loo}. Extending $(m_i)$ by $0$ to the left and $1$ to the right, the min--max characterization $m_j = \max_{l \le j} \min_{u \ge j} \bar y_{l:u} = \min_{u \ge j} \max_{l \le j} \bar y_{l:u}$ implies $a_i \ge m_{i-r+1} - 1/r$ (when $y_i = 1$) and $b_i \le m_{i+r-1} + 1/r$ (when $y_i = 0$), yielding $d_i \le m_{i+r-1} - m_{i-r+1} + 1/r$ (compare \citealp{kotlowski2017random}). Summing over $i = 1, \dots, N$ telescopes to $\sum_{i=1}^N d_i \le 2(r - 1) + N/r$; choosing $r = \lceil \sqrt{N/2} \rceil$ and bounding $\log(1 + d_i) \le d_i$ and $\mu_i(1-\mu_i)d_i(2 - d_i) \le d_i/2$ gives $\frac{1}{N}\sum e_i \le c\sqrt{2/N}$. Finally, because PAV minimizes every in-sample Bregman divergence—including both squared loss and binary log loss—over all nondecreasing sequences \citep{robertson1988order}, $\frac{1}{N}\sum_{i=1}^N L(m_i, y_i) \le \frac{1}{N}\sum_{i=1}^N L(g(s_i), y_i)$ sample by sample; taking expectations and using exchangeability proves~\eqref{eq:va_oracle}. Part~(3) follows from the min--max formula on the $K$-block construction, where flipping any $1$ to $0$ drops the suffix average by at least $1/K$ and flipping any $0$ to $1$ raises the prefix average by at least $1/K$.
\end{proof}

Theorem~\ref{thm:va_oracle} delivers an actionable guarantee: Venn--Abers calibration is never worse in expectation than the raw probability—or the best monotone recalibration of the score—by more than $c\sqrt{2/N}$, and because isotonic regression is equivalent to constructing the ROC convex hull \citep{fawcett2007pav}, Venn--Abers preserves monotone score ordering up to isotonic pooling. By contrast, normalizing label-conditional split conformal $p$-values $p_1(s) = (1 + \#\{S_i^+ \le s\})/(m_1 + 1)$ and $p_0(s) = (1 + \#\{S_i^- \ge s\})/(m_0 + 1)$ into $q(s) = p_1(s)/(p_1(s) + p_0(s))$ carries neither a posterior nor a coverage guarantee for its components, and barely moves discrimination under continuous scores:

\begin{proposition}[Exact Finite-Sample ROC AUC Identity and Realized Bound for Conformal Ranks]\label{prop:auc_bounds}
Consider binary classification with independent test pair $(S^+, S^-)$ and label-conditional calibration counts $(m_1, m_0)$ drawn independently from atomless class-conditional score laws, with ties receiving credit $1/2$ in ROC AUC. Define $\Delta\AUC(C) = \AUC(q \given C) - \AUC(S)$ for $q = p_1 / (p_1 + p_0)$. Let $Y_{\min}$ and $Y_{\max}$ denote the binary labels at the smallest and largest scores in the pooled sample of $m_1 + 1$ positives and $m_0 + 1$ negatives. Then:
\begin{equation}\label{eq:auc_exact}
  \E[\Delta\AUC] \;=\; \frac{\E[Y_{\min} - Y_{\max}]}{2(m_1 + 1)(m_0 + 1)}, \qquad
  \big|\E[\Delta\AUC]\big| \;\le\; \frac{1}{2(m_1 + 1)(m_0 + 1)},
\end{equation}
and whenever $\Pr(Y = 1 \given S = s)$ is nondecreasing in $s$, $\E[\Delta\AUC] \le 0$. Moreover, for individual calibration realizations $C$,
\begin{equation}\label{eq:auc_realized}
  \E\big[|\Delta\AUC(C)|\big] \;\le\; \frac{1}{\max(m_1 + 1, m_0 + 1)}.
\end{equation}
\end{proposition}

\begin{proof}
Because $q$ is constant between pooled calibration scores and strictly increases across every calibration score, a held-out opposite-label pair $(S^+, S^-)$ becomes tied under $q$ if and only if the two test points are adjacent in the sorted pooled sample of $N = m_1 + m_0 + 2$ observations. A tie adds $+1/2$ on an inverted pair ($y_i = 1, y_{i+1} = 0$) and $-1/2$ on a correctly ordered pair ($y_i = 0, y_{i+1} = 1$). Summing $\frac{1}{2}(y_i - y_{i+1})$ across all $N - 1$ adjacent positions telescopes to $(y_1 - y_N)/2 = (Y_{\min} - Y_{\max})/2$; dividing by the $(m_1 + 1)(m_0 + 1)$ equally likely opposite-label holdout choices gives~\eqref{eq:auc_exact}. If $\Pr(Y=1 \given S=s)$ is nondecreasing, conditioning on the ordered extreme scores yields $\E[Y_{\min}] \le \E[Y_{\max}]$, so $\E[\Delta\AUC] \le 0$. For~\eqref{eq:auc_realized}, $|\Delta\AUC(C)| \le T(C)/2$ where $T(C)$ is the conditional tie probability of $(S^+, S^-)$. Averaging over holdouts gives $\E[T(C)] = \E[R] / ((m_1+1)(m_0+1))$, where $R$ counts adjacent opposite-label pairs in the sorted pooled sample; since every minority-class observation touches at most two neighbors, $R \le 2\min(m_1+1, m_0+1)$, yielding $\E[|\Delta\AUC(C)|] \le \frac{1}{2}\E[T(C)] \le 1/\max(m_1+1, m_0+1)$.
\end{proof}

At $m_1 = m_0 = 100$ calibration observations per class, Proposition~\ref{prop:auc_bounds} bounds $|\E[\Delta\AUC]| < 5 \times 10^{-5}$ under continuous scores, demonstrating that large reported AUC shifts from rank conformalization stem from discrete score ties or ordering changes rather than continuous-score recalibration. For probability calibration in practice, Venn--Abers (Theorem~\ref{thm:va_oracle}) provides a stronger theoretical foundation.

\subsection{Score-Guided Conformalization (\texttt{ScoreGuidedConformal})}\label{sec:score_guided}

Theorem~\ref{thm:mcb_dsc} reveals a practical design failure of fixed-score conformal pipelines: choosing a single-shape residual score on a covariate-dependent multimodal or shape-shifting law destroys conditional discrimination ($\Delta\DSC \gg 0$), whereas applying noisy local scaling or unregularized quantile adjustments on a near-homoscedastic process inflates estimation variance ($\Delta\MCB < 0$). Selecting the conformity-score family using the calibration fold $\mathcal{D}_{\mathrm{cal}}$ directly breaks exchangeability and invalidates finite-sample coverage.

We resolve this tension with a two-stage procedure, \texttt{ScoreGuidedConformal}:
\begin{enumerate}
  \item \textbf{Stage~1 (Inside-training $K$-fold OOF proper-score selection):} Partition the proper training set $\mathcal{D}_{\mathrm{tr}}$ into $K$ folds. On each fold, fit the base distributional forecaster on an inner training sub-split, calibrate each candidate conformity family $m \in \mathcal{M}$ (for example, unnormalized residual CPS, difficulty-normalized CPS, covariate-partitioned Mondrian normalized CPS, scale-interpolated CQR with $\rho \in \{0, 0.5, 1\}$, and distributional conformal prediction) on the inner calibration sub-split, and evaluate the target proper scoring rule $S$ (CRPS or WIS) on the held-out fold. Select
  \begin{equation}\label{eq:sgc_select}
    m^\star \;=\; \arg\min_{m \in \mathcal{M}} \widehat{\mathcal{L}}_{\mathrm{OOF}}^{(S)}(m; \mathcal{D}_{\mathrm{tr}}),
  \end{equation}
  breaking ties deterministically. The calibration fold $\mathcal{D}_{\mathrm{cal}}$ is never inspected in Stage~1.
  \item \textbf{Stage~2 (Untouched split conformal calibration):} Refit the base distributional forecaster $\hat F_0$ on full $\mathcal{D}_{\mathrm{tr}}$, freeze $(\hat F_0, m^\star)$, and compute split conformal quantiles once on the independent calibration set $\mathcal{D}_{\mathrm{cal}}$ of size $n_{\mathrm{cal}}$.
\end{enumerate}

\begin{proposition}[Finite-Sample Validity Preservation of \texttt{ScoreGuidedConformal}]\label{prop:sgc_valid}
Suppose the combined sample $\mathcal{D}_{\mathrm{cal}} \cup \{(X_{\mathrm{test}}, Y_{\mathrm{test}})\}$ is exchangeable conditional on $\mathcal{D}_{\mathrm{tr}}$, and every candidate conformity family $m \in \mathcal{M}$ maps $(\hat F_0, \mathcal{D}_{\mathrm{cal}})$ to a valid split conformal prediction set $\hat C_\alpha^{(m)}(X_{\mathrm{test}})$ at level $1 - \alpha$ (including Mondrian sets when bin edges are fitted on $\mathcal{D}_{\mathrm{tr}}$ or symmetrically across $\mathcal{D}_{\mathrm{cal}}$). Then the \texttt{ScoreGuidedConformal} prediction set $\hat C_\alpha^{(m^\star)}(X_{\mathrm{test}})$ satisfies both conditional and marginal finite-sample validity:
\begin{equation}\label{eq:sgc_valid}
  \Pr\!\big(Y_{\mathrm{test}} \in \hat C_\alpha^{(m^\star)}(X_{\mathrm{test}}) \,\big|\, \mathcal{D}_{\mathrm{tr}}\big) \;\ge\; 1 - \alpha,
  \qquad
  \Pr\!\big(Y_{\mathrm{test}} \in \hat C_\alpha^{(m^\star)}(X_{\mathrm{test}})\big) \;\ge\; 1 - \alpha.
\end{equation}
\end{proposition}

\begin{proof}
Both the fitted base predictor $\hat F_0$ and the selected conformity family $m^\star$ in~\eqref{eq:sgc_select} are measurable functions of $\mathcal{D}_{\mathrm{tr}}$ (and any independent fold-splitting randomness). Conditioning on $\mathcal{D}_{\mathrm{tr}}$ fixes $(\hat F_0, m^\star)$ deterministically; under conditional exchangeability of $\mathcal{D}_{\mathrm{cal}} \cup \{(X_{\mathrm{test}}, Y_{\mathrm{test}})\}$, the induced conformity scores under $m^\star$ remain exchangeable, yielding the conditional bound in~\eqref{eq:sgc_valid} by the standard finite-sample rank inequality \citep{vovk2005algorithmic,lei2018distribution}. Taking expectation over $\mathcal{D}_{\mathrm{tr}}$ gives the marginal bound.
\end{proof}

Intuitively, \texttt{ScoreGuidedConformal} separates proper-score optimization (Stage~1, targeting $\max(\Delta\MCB - \Delta\DSC)$ inside $\mathcal{D}_{\mathrm{tr}}$) from distribution-free coverage certification (Stage~2, on untouched $\mathcal{D}_{\mathrm{cal}}$). Section~\ref{sec:bimodal_exp} demonstrates empirically that it automatically rejects single-shape residual CPS on bimodal conditional distributions while reverting to normalized CPS on unimodal heteroscedastic location--scale processes.

\section{Empirical Verification}\label{sec:empirical}

We test every major component of the theory across four complementary studies: (1)~a controlled matched-$(\hat\mu, \hat\sigma)$ ablation under oracle and estimated predictors (Theorem~\ref{thm:collapse}), (2)~a 20-seed bimodal $R \not\perp X$ and unimodal heavy-tail CORP MCB--DSC evaluation of \texttt{ScoreGuidedConformal} bridging \citet{landsgesell2026distributional} (Theorem~\ref{thm:mcb_dsc} and Proposition~\ref{prop:sgc_valid}), (3)~a non-uniform-law and cross-modality tabular validation spanning 240 regression cells and TabArena-v0.1 classification foundation models (Theorems~\ref{thm:cqr_breakeven} and~\ref{thm:va_oracle}), and (4)~a 407-dataset time-series foundation-model Pareto re-analysis using multi-level fold-wise \AMCE.

\subsection{Controlled Matched-\texorpdfstring{$(\hat\mu, \hat\sigma)$}{(mu, sigma)} Ablation: Oracle and Estimated Predictors}\label{sec:ablation}

To separate volatility normalization, nonparametric innovation estimation, conformal rank adjustment, and Mondrian conditioning with zero pipeline confounding, we hold $(\hat\mu, \hat\sigma)$ strictly identical across all seven estimators over 20 paired seeds ($n_{\mathrm{cal}} = 1{,}500$, $n_{\mathrm{test}} = 2{,}000$, $X \sim \mathrm{Unif}[-2, 2]$, $\mu(x) = 1.2\sin(1.4x) + 0.5x$, $\sigma(x) = 0.25 + 1.35/(1 + e^{-2.2x})$, a $5.95\times$ volatility range across $[-2, 2]$ and $6.4\times$ asymptotically) across three regimes:
\begin{itemize}
  \item \textbf{Regime~A (Skewed Heavy-Tailed Location--Scale):} $\varepsilon \perp X$ drawn from a zero-mean, unit-variance asymmetric mixture ($75\%$ shifted left, $25\%$ shifted right) of Student-$t_{4.5}$ innovations.
  \item \textbf{Regime~B (Exact Gaussian Location--Scale):} $\varepsilon \sim \mathcal{N}(0,1)$ independent of $X$ (best case for parametric Gaussian).
  \item \textbf{Regime~C (Covariate-Dependent Shape Shift):} $\varepsilon$ takes the right-skewed law of Regime~A for $X < 0$ and its reflection $-\varepsilon$ for $X \ge 0$, violating global location--scale invariance ($I(Z; X) > 0$).
\end{itemize}
We evaluate two predictor settings: (i)~\textbf{Oracle $(\mu, \sigma)$}, illustrating Theorem~\ref{thm:collapse} and Corollary~\ref{cor:oracle}, and (ii)~\textbf{Estimated $(\hat\mu, \hat\sigma)$}, where $\hat\mu$ is a cubic B-spline Ridge regressor (10 knots) and $\log \hat\sigma$ is a cubic B-spline Ridge regressor (8 knots) fitted strictly on an independent training fold ($n_{\mathrm{train}} = 1{,}500$) using 5-fold out-of-fold log-absolute residuals. To compute held-out negative log-score for nonparametric standardized scores, we form $\hat p_{Z,n}$ via Scott's-rule Gaussian KDE mixed with a $0.5\%$ Student-$t_3$ tail floor (strictly positive on $\R$), while computing CRPS via a shared 400-point quantile grid and 11-interval WIS directly from the finite-sample empirical CDF (Normalized Empirical Pool) versus the exact $1/(n+1)$ order-statistic conformal CDF (Normalized CPS) and 4-bin covariate-partitioned Mondrian Normalized CPS. By construction, Normalized Empirical Pool and Normalized CPS share the identical KDE NLL and 400-point grid CRPS estimators, isolating the finite-sample $1/(n+1)$ conformal rank adjustment specifically in WIS and Cov95. Parametric baselines (fitted Gaussian, Laplace, and MLE Student-$t$ with degrees of freedom clipped to $[2.1, 200]$) share the identical $(\hat\mu, \hat\sigma)$.

\begin{figure}[t]
  \centering
  \includegraphics[width=\textwidth]{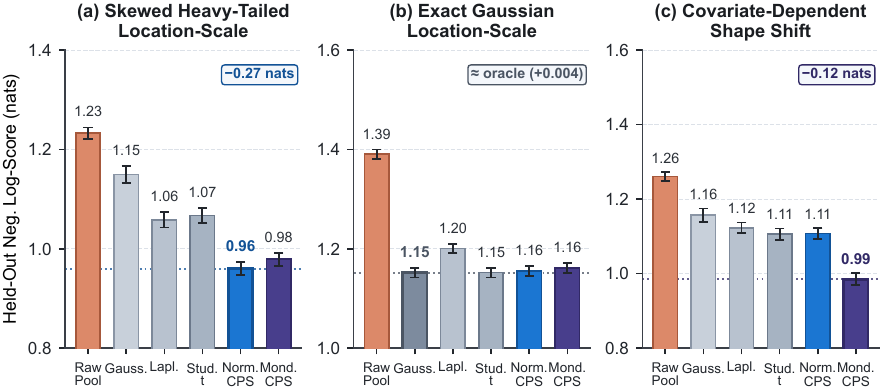}
  \caption{Controlled matched-$(\hat\mu, \hat\sigma)$ oracle ablation across 20 paired seeds ($n_{\mathrm{cal}}=1{,}500$, $n_{\mathrm{test}}=2{,}000$; error bars show $\pm 1.96\,$SE). Holding $(\hat\mu, \hat\sigma)$ identical: (a)~on skewed heavy-tailed location--scale innovations, normalized nonparametric pooling removes the $+0.27\,$nat raw-pooling gap and beats matched Gaussian ($-0.19\,$nats), Laplace ($-0.10\,$nats), and Student-$t$ ($-0.11\,$nats); (b)~on exact Gaussian innovations, it matches fitted Gaussian within $0.0035\,$nats ($0.0043\,$nats above the true $\mathcal{N}(0,1)$ oracle at $1.1512\,$nats) while Laplace pays $+0.049\,$nats; (c)~on covariate-dependent shape shifts ($I(Z; X) > 0$), global normalization leaves residual regret that 4-bin Mondrian Normalized CPS closes ($1.11 \to 0.99\,$nats). Table~\ref{tab:ablation} confirms the identical pattern under independently estimated $(\hat\mu, \hat\sigma)$.}
  \label{fig:ablation}
\end{figure}

\begin{table}[t]
\centering
\caption{Controlled Matched-$(\hat\mu, \hat\sigma)$ Ablation (20 Paired Seeds; Lower Is Better for NLL, CRPS, and WIS; Target Cov95 $= 95.0\%$). Left columns report Oracle $(\mu, \sigma)$ illustrating Theorem~\ref{thm:collapse}; right columns report independently Estimated $(\hat\mu, \hat\sigma)$ fitted on $n_{\mathrm{train}} = 1{,}500$ via B-spline Ridge and 5-fold OOF log-residual scale. Normalized Empirical Pool and Normalized CPS share the identical KDE NLL and 400-point grid CRPS computations by construction and differ in the finite-sample conformal rank shift applied to WIS and Cov95. Bold marks the best value per metric column within each regime.}
\label{tab:ablation}
\footnotesize
\setlength{\tabcolsep}{3.6pt}
\resizebox{\textwidth}{!}{%
\begin{tabular}{@{}llrrrrrrrr@{}}
\toprule
& & \multicolumn{4}{c}{Oracle $(\mu, \sigma)$} & \multicolumn{4}{c}{Estimated $(\hat\mu, \hat\sigma)$} \\
\cmidrule(lr){3-6} \cmidrule(lr){7-10}
Regime & Estimator (Identical $\hat\mu, \hat\sigma$) & NLL & CRPS & WIS & Cov95 & NLL & CRPS & WIS & Cov95 \\
\midrule
A: Skewed & Raw Residual Pool (2002) & 1.2328 & 0.5142 & 0.4639 & 95.1\% & 1.2291 & 0.5137 & 0.4635 & 95.2\% \\
Heavy- & Parametric Gaussian & 1.1500 & 0.4973 & 0.4467 & 94.0\% & 1.1714 & 0.4995 & 0.4490 & 94.1\% \\
Tailed & Parametric Laplace & 1.0585 & 0.4926 & 0.4438 & 93.2\% & 1.0746 & 0.4953 & 0.4465 & 93.1\% \\
& Parametric Student-$t$ (MLE) & 1.0671 & 0.4925 & 0.4437 & 94.5\% & 1.0794 & 0.4951 & 0.4464 & 94.3\% \\
& Normalized Empirical Pool & \textbf{0.9600} & \textbf{0.4784} & \textbf{0.4289} & 94.9\% & \textbf{0.9760} & \textbf{0.4807} & \textbf{0.4312} & 95.0\% \\
& Normalized CPS & \textbf{0.9600} & \textbf{0.4784} & \textbf{0.4289} & 95.1\% & \textbf{0.9760} & \textbf{0.4807} & \textbf{0.4312} & 95.2\% \\
& Mondrian Norm.\ CPS (4 bins) & 0.9790 & 0.4798 & 0.4302 & 95.3\% & 0.9874 & \textbf{0.4807} & 0.4314 & 95.3\% \\
\midrule
B: Exact & Raw Residual Pool (2002) & 1.3905 & 0.5577 & 0.5011 & 95.2\% & 1.3943 & 0.5619 & 0.5048 & 95.0\% \\
Gaussian & Parametric Gaussian & \textbf{1.1520} & \textbf{0.5212} & \textbf{0.4650} & 95.2\% & \textbf{1.1552} & \textbf{0.5246} & \textbf{0.4680} & 95.1\% \\
& Parametric Laplace & 1.2011 & 0.5239 & 0.4685 & 98.5\% & 1.2023 & 0.5274 & 0.4715 & 98.3\% \\
& Parametric Student-$t$ (MLE) & 1.1521 & \textbf{0.5212} & \textbf{0.4650} & 95.3\% & \textbf{1.1552} & \textbf{0.5246} & \textbf{0.4680} & 95.2\% \\
& Normalized Empirical Pool & 1.1555 & 0.5213 & 0.4651 & 95.1\% & 1.1577 & 0.5247 & 0.4681 & 95.0\% \\
& Normalized CPS & 1.1555 & 0.5213 & 0.4651 & 95.2\% & 1.1577 & 0.5247 & 0.4681 & 95.2\% \\
& Mondrian Norm.\ CPS (4 bins) & 1.1615 & 0.5225 & 0.4663 & 95.4\% & 1.1615 & 0.5254 & 0.4689 & 95.5\% \\
\midrule
C: Shape & Raw Residual Pool (2002) & 1.2607 & 0.5249 & 0.4736 & 94.9\% & 1.2655 & 0.5231 & 0.4720 & 95.3\% \\
Shift & Parametric Gaussian & 1.1570 & 0.5011 & 0.4502 & 93.9\% & 1.1587 & 0.5006 & 0.4497 & 94.2\% \\
($X$-Skew) & Parametric Laplace & 1.1233 & 0.4997 & 0.4489 & 95.8\% & 1.1336 & 0.4992 & 0.4484 & 95.9\% \\
& Parametric Student-$t$ (MLE) & 1.1059 & 0.4987 & 0.4479 & 94.3\% & 1.1139 & 0.4979 & 0.4473 & 94.5\% \\
& Normalized Empirical Pool & 1.1073 & 0.4987 & 0.4479 & 94.9\% & 1.1111 & 0.4978 & 0.4471 & 94.8\% \\
& Normalized CPS & 1.1073 & 0.4987 & 0.4479 & 95.1\% & 1.1111 & 0.4978 & 0.4470 & 95.0\% \\
& Mondrian Norm.\ CPS (4 bins) & \textbf{0.9854} & \textbf{0.4847} & \textbf{0.4347} & 95.2\% & \textbf{0.9914} & \textbf{0.4816} & \textbf{0.4320} & 95.2\% \\
\bottomrule
\end{tabular}}
\end{table}

Figure~\ref{fig:ablation} and Table~\ref{tab:ablation} isolate each mechanism cleanly under both oracle and estimated $(\hat\mu, \hat\sigma)$:
\begin{enumerate}
  \item \textbf{Scale normalization and nonparametric innovation recovery drive proper-score gains:} In Regime~A with estimated $(\hat\mu, \hat\sigma)$, Normalized CPS lowers NLL by $-0.253\,$nats over Raw Residual Pooling and beats matched Gaussian ($-0.195\,$nats), Laplace ($-0.099\,$nats), and Student-$t$ ($-0.103\,$nats), with parallel reductions in CRPS ($0.4807$ vs.\ $0.4951$--$0.5137$) and WIS ($0.4312$ vs.\ $0.4464$--$0.4635$). The conformal $1/(n+1)$ rank shift alters WIS negligibly on these smooth regimes ($+1.1\times 10^{-5} \pm 1.4\times 10^{-5}$ in estimated Regime~A, though without a universal $O(1/n)$ rate guarantee when target quantiles straddle gaps of zero density, where spacing shifts can decay at $O(n^{-1/2})$).
  \item \textbf{Negligible efficiency tax under correct parametric specification:} In Regime~B (exact Gaussian innovations) with estimated $(\hat\mu, \hat\sigma)$, Normalized CPS stays within $0.0025\,$nats of matched Gaussian ($1.1577$ vs.\ $1.1552$; CRPS $0.5247$ vs.\ $0.5246$), whereas misspecified Parametric Laplace pays $+0.047\,$nats and overcovers at $98.3\%$.
  \item \textbf{Mondrian conditioning resolves covariate-dependent shape shifts:} In Regime~C, global location--scale normalization leaves $I(Z; X) > 0$ (NLL $1.1111$ estimated), and 4-bin Mondrian Normalized CPS closes the remaining shape gap cleanly (NLL $0.9914$, CRPS $0.4816$, WIS $0.4320$, Cov95 $95.2\%$).
\end{enumerate}

\subsection{Bimodal \texorpdfstring{$R \not\perp X$}{R not indep X} CORP MCB--DSC Audit and \texttt{ScoreGuidedConformal}}\label{sec:bimodal_exp}

To test Theorem~\ref{thm:mcb_dsc} and Proposition~\ref{prop:sgc_valid} directly on the failure mode highlighted in Figure~8 of \citet{landsgesell2026distributional}, we evaluate 20 paired seeds ($n_{\mathrm{tr}} = 1{,}000$, $n_{\mathrm{cal}} = 500$, $n_{\mathrm{test}} = 1{,}500$, $X \sim \mathrm{Unif}[-2, 2]$) on two contrasting regimes:
\begin{itemize}
  \item \textbf{Bimodal Pitchfork ($R \not\perp X$):} Unimodal $\mathcal{N}(0.4X, 0.35^2)$ for $X < 0$, bifurcating smoothly for $X \ge 0$ into a symmetric two-mode mixture $\frac{1}{2}\mathcal{N}(-m(X), 0.28^2) + \frac{1}{2}\mathcal{N}(+m(X), 0.28^2)$ with $m(X) = 0.35 + 1.15 X$.
  \item \textbf{Unimodal Heavy-Tailed Location--Scale:} The heteroscedastic skewed Student-$t_{4.5}$ process of Regime~A, where global location--scale normalization is structurally matched.
\end{itemize}
All methods share an identical local-kernel conditional quantile base forecaster shrunk by $0.78$ around the conditional median to emulate an under-dispersed distributional foundation model (\texttt{Raw Dist. Base}). We evaluate held-out CRPS via exact finite-sample CORP isotonic decomposition ($\mathrm{CRPS} = \UNC + \MCB - \DSC$, verifying maximum algebraic identity error $\le 1.5 \times 10^{-15}$ across all 280 regime--method--seed evaluations), 9-level WIS ($\alpha \in \{0.10, \dots, 0.90\}$), multi-level fold-wise \AMCE\ across all 9 nominal levels, 90\% empirical coverage, and tail-floored NLL. \texttt{ScoreGuidedConformal} selects among all 7 candidate families via 5-fold OOF CRPS strictly inside $\mathcal{D}_{\mathrm{tr}}$ before untouched calibration on $\mathcal{D}_{\mathrm{cal}}$.

\begin{figure}[t]
  \centering
  \includegraphics[width=\textwidth]{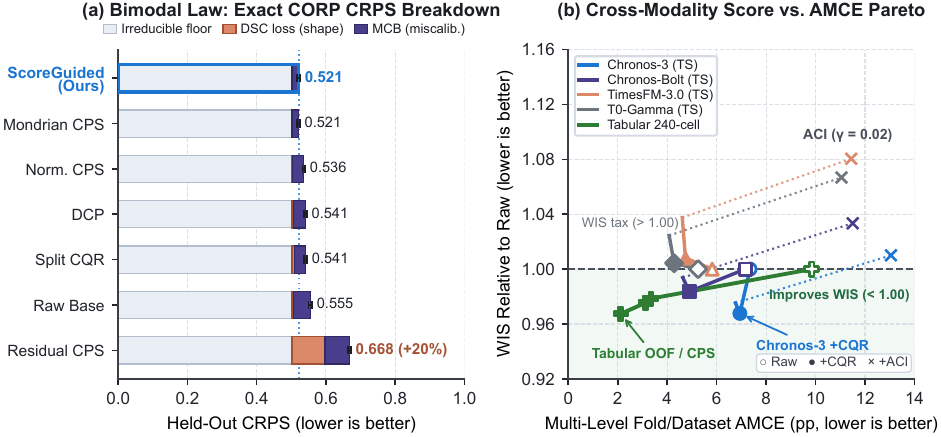}
  \caption{(a)~Bimodal conditional pitchfork ($R \not\perp X$, 20 paired seeds; error bars $\pm 1.96\,$SE): exact CORP CRPS decomposition ($\mathrm{CRPS} = \UNC + \MCB - \DSC$, max identity error $7.8 \times 10^{-16}$) showing why single-shape \texttt{Res.\ CPS} worsens CRPS by $+20.3\%$ ($0.555 \to 0.668$) via severe discrimination collapse ($\DSC: 0.173 \to 0.083$), whereas \texttt{ScoreGuidedConformal} automatically avoids residual pooling and achieves $0.521$ CRPS with minimal \MCB. (b)~Cross-modality Proper-Score vs.\ Multi-Level Fold-\AMCE\ Pareto frontier across 407 time-series datasets (\texttt{Chronos-3}, \texttt{Chronos-Bolt}, \texttt{TimesFM-3.0}, \texttt{T0-Gamma}; open = Raw, solid = CQR, dotted to $\times$ = \texttt{ACI\_CQR}) and 240 real tabular cells (\texttt{Raw} $\to$ \texttt{CQR\_Add} $\to$ \texttt{AS\_OOF\_Sort} $\to$ \texttt{CPS\_Fair}).}
  \label{fig:mcb_pareto}
\end{figure}

\begin{table}[t]
\centering
\caption{Exact CORP MCB--DSC Decomposition and \texttt{ScoreGuidedConformal} Across 20 Paired Seeds ($n_{\mathrm{tr}}=1{,}000$, $n_{\mathrm{cal}}=500$, $n_{\mathrm{test}}=1{,}500$; Max Identity Error $|\mathrm{CRPS} - (\UNC + \MCB - \DSC)| \le 1.5 \times 10^{-15}$). Lower is better for CRPS, \MCB, WIS, \AMCE, and NLL; higher is better for \DSC; target Cov90 $= 90.0\%$. Bold marks the single best value per metric column within each regime.}
\label{tab:bimodal}
\footnotesize
\setlength{\tabcolsep}{4.0pt}
\begin{tabular}{@{}llrrrrrrrr@{}}
\toprule
Regime & Method & CRPS & UNC & MCB & DSC & WIS & AMCE (pp) & Cov90 & NLL \\
\midrule
Bimodal & \texttt{Raw Dist. Base} & 0.5551 & 0.6803 & 0.0481 & 0.1733 & 0.5825 & 16.37 & 69.4\% & 1.2045 \\
Pitchfork & \texttt{Residual CPS} & 0.6680 & 0.6803 & 0.0704 & 0.0827 & 0.6998 & 1.93 & 89.4\% & 1.5397 \\
($R \not\perp X$) & \texttt{Norm. CPS} & 0.5360 & 0.6803 & 0.0330 & 0.1772 & 0.5619 & 2.01 & 90.3\% & 0.9363 \\
& \texttt{Mondrian Norm. CPS} & \textbf{0.5209} & 0.6803 & \textbf{0.0187} & \textbf{0.1781} & \textbf{0.5455} & 2.06 & 91.1\% & 0.8452 \\
& \texttt{Split CQR ($\rho{=}0$)} & 0.5414 & 0.6803 & 0.0327 & 0.1715 & 0.5695 & \textbf{1.86} & \textbf{90.0\%} & 0.9798 \\
& \texttt{DCP} & 0.5409 & 0.6803 & 0.0340 & 0.1734 & 0.5673 & 3.60 & 77.4\% & 1.3250 \\
& \texttt{ScoreGuidedConformal} & 0.5211 & 0.6803 & 0.0187 & 0.1779 & 0.5470 & 2.05 & 91.1\% & \textbf{0.8415} \\
\midrule
Unimodal & \texttt{Raw Dist. Base} & 0.4913 & 0.9652 & 0.0192 & 0.4931 & 0.5141 & 4.48 & 83.5\% & 1.1306 \\
Heavy- & \texttt{Residual CPS} & 0.5227 & 0.9652 & 0.0515 & 0.4939 & 0.5557 & 1.56 & 89.9\% & 1.2975 \\
Tailed & \texttt{Norm. CPS} & \textbf{0.4883} & 0.9652 & 0.0174 & \textbf{0.4944} & 0.5248 & 1.47 & 89.8\% & \textbf{1.0268} \\
& \texttt{Mondrian Norm. CPS} & 0.4898 & 0.9652 & 0.0185 & 0.4939 & 0.5253 & 1.47 & 90.3\% & 1.1295 \\
& \texttt{Split CQR ($\rho{=}0$)} & 0.4896 & 0.9652 & 0.0175 & 0.4932 & 0.5128 & 1.62 & \textbf{90.0\%} & 1.1345 \\
& \texttt{DCP} & 0.4889 & 0.9652 & \textbf{0.0170} & 0.4933 & \textbf{0.5115} & 1.55 & 89.0\% & 1.1417 \\
& \texttt{ScoreGuidedConformal} & 0.4884 & 0.9652 & 0.0173 & 0.4940 & 0.5219 & \textbf{1.45} & 89.8\% & 1.0577 \\
\bottomrule
\end{tabular}
\end{table}

Figure~\ref{fig:mcb_pareto}(a) and Table~\ref{tab:bimodal} make Theorem~\ref{thm:mcb_dsc} visually unmistakable. On the bimodal pitchfork, single-shape \texttt{Residual CPS} cuts multi-level \AMCE\ from $16.37$ pp to $1.93$ pp ($89.4\%$ Cov90), yet collapses conditional discrimination by more than half ($\DSC: 0.1733 \to 0.0827$, $\Delta\DSC = +0.0906$) and increases \MCB\ to $0.0704$, degrading CRPS by $+20.3\%$ ($0.5551 \to 0.6680$) and WIS by $+20.1\%$. By contrast, \texttt{ScoreGuidedConformal} automatically selects localized \texttt{Mondrian Norm.\ CPS} on $17/20$ seeds and scaled \texttt{CQR ($\rho{=}1$)} on $3/20$ seeds ($0/20$ \texttt{Residual CPS}), cutting CRPS to $0.5211$ ($-6.1\%$ vs.\ Raw, $-22.0\%$ vs.\ \texttt{Residual CPS}) and achieving the lowest NLL ($0.8415$) with $91.1\%$ coverage. On the unimodal heavy-tailed process, \texttt{ScoreGuidedConformal} automatically switches, selecting \texttt{Norm.\ CPS} on $13/20$ seeds (with $0/20$ \texttt{Residual CPS}), matching the regime-optimal \texttt{Norm.\ CPS} within $0.0001$ CRPS ($0.4884$ vs.\ $0.4883$) while attaining the best multi-level \AMCE\ ($1.45$ pp).

\subsection{Break-Even Validation and Cross-Modality Tabular Pareto}\label{sec:breakeven_emp}

Theorem~\ref{thm:cqr_breakeven} and Corollary~\ref{cor:onesd_shrink} make two directly testable predictions: first, the uniform one-SD threshold $\sqrt{D_n}$ should remain a tight approximation under realistic non-uniform residual laws; second, on real exchangeable split-CQR benchmarks, the sign and magnitude of WIS improvement should separate cleanly across $z = |b - \tau|/\sqrt{D_{n_{\mathrm{cal}}}} = 1$.

\begin{figure}[t]
  \centering
  \includegraphics[width=\textwidth]{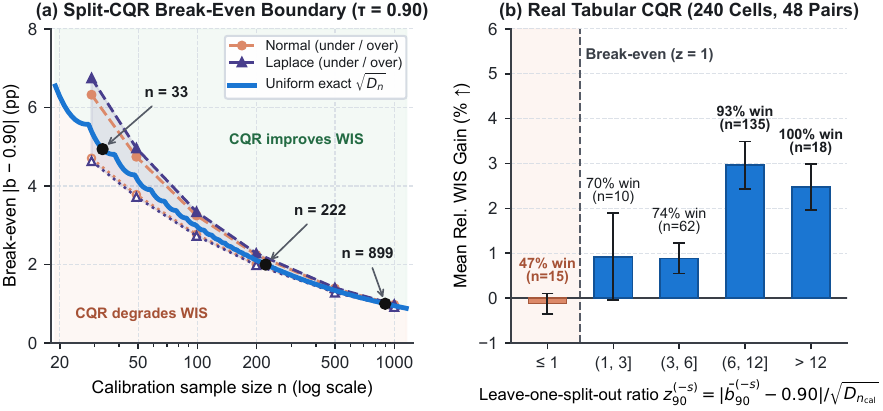}
  \caption{Break-even analysis of split CQR ($\tau = 0.90$). (a)~Exact Uniform threshold $\sqrt{D_n}$ (blue, annotated at general-$n$ thresholds $n = 33, 222, 899$) versus numerical break-even initial coverage errors under symmetric Gaussian (coral) and Laplace (indigo) laws across $n \in [29, 999]$; for every $n \ge 99$, both non-uniform laws remain within $\pm 12\%$ of $\sqrt{D_n}$ ($\pm 3.3\%$ at $n = 999$). (b)~Descriptive leave-one-split-out breakdown across 240 real tabular regression cells (12 datasets $\times$ 4 learners $\times$ 5 splits; error bars show $\pm 1.96\,$SE across cells). The 15 sub-threshold cells ($z_{90}^{(-s)} \le 1$, all from three \texttt{QuantileForest} pairs) show $46.7\%$ wins and $-0.12\%$ mean gain, whereas cells with $z_{90}^{(-s)} > 1$ show $87.1\%$ wins and $+2.26\%$ mean gain.}
  \label{fig:breakeven}
\end{figure}

\paragraph{Non-uniform residual laws (Gaussian and Laplace).}
Figure~\ref{fig:breakeven}(a) computes exact numerical break-even coverage errors at $\tau = 0.90$ for symmetric Gaussian and Laplace outcomes against the Uniform closed form $\sqrt{D_n}$. Because decaying tails make over-wide intervals slightly less costly to contract than under-wide intervals are to expand, the two branches bracket $\sqrt{D_n}$ closely: at $n = 99$ ($\sqrt{D_{99}} = 2.99$ pp), Gaussian break-even is $3.25$ pp under-coverage ($1.09\times$) and $2.77$ pp over-coverage ($0.93\times$), while Laplace is $3.34$ pp ($1.12\times$) and $2.73$ pp ($0.91\times$). By $n = 999$ ($\sqrt{D_{999}} = 0.95$ pp), both laws lie within $\pm 3.3\%$ of $\sqrt{D_n}$ ($0.93$--$0.98$ pp). Thus, the one-SD rule transfers quantitatively beyond uniform toy distributions.

\paragraph{Real-world tabular evaluation (240 cells, 48 dataset--model pairs).}
We next examine ordinary additive split CQR against raw multi-quantile predictions across 240 full-size real regression cells spanning 12 standard tabular benchmarks (\texttt{abalone}, \texttt{airfoil}, \texttt{california\_housing}, \texttt{concrete}, \texttt{cpu\_small}, \texttt{diabetes}, \texttt{energy\_efficiency}, \texttt{kin8nm}, \texttt{red\_wine}, \texttt{space\_ga}, \texttt{superconduct}, \texttt{white\_wine}; calibration sizes $n_{\mathrm{cal}} \in [89, 4{,}253]$), 4 early-stopped base learners (CatBoost, LightGBM, XGBoost, and Quantile Random Forest), and 5 random splits per dataset--model pair. To avoid reusing the target split's own test outcomes when estimating raw coverage, for each cell $(d, m, s)$ we compute the leave-one-split-out $90\%$ coverage $\bar b_{90}^{(-s)}$ from the other four splits of the same dataset (noting that training and calibration rows overlap across splits, so splits are not independent) and form $z_{90}^{(-s)} = |\bar b_{90}^{(-s)} - 0.90| / \sqrt{D_{n_{\mathrm{cal}}}}$.

Figure~\ref{fig:breakeven}(b) illustrates both the directional agreement with Corollary~\ref{cor:onesd_shrink} and the limits of what this benchmark can resolve. In the sub-threshold bin ($z_{90}^{(-s)} \le 1$, $n = 15$ cells), split CQR wins on $7/15$ ($46.7\%$) cells with slightly negative median ($-0.02\%$) and mean ($-0.12\% \pm 0.12\%$) WIS gain; above $z = 1$ ($n = 225$ cells), split CQR wins on $196/225$ ($87.1\%$) cells with $+1.06\%$ median and $+2.26\%$ mean gain. However, three caveats keep these tabular results strictly descriptive rather than a sharp test of the boundary location: (i)~all 15 sub-threshold cells come from just three dataset--model pairs (\texttt{QuantileForest} on \texttt{diabetes}, \texttt{energy\_efficiency}, and \texttt{space\_ga}, 5 splits each, winning $2/5$, $3/5$, and $2/5$), confounding the contrast with the base learner; (ii)~because raw base models are heavily miscalibrated on average (mean raw $90\%$ coverage $83.4\%$), CQR already wins in $203/240$ ($84.6\%$) cells overall, so predicting improvement via $z_{90}^{(-s)} > 1$ achieves $204/240$ ($85.0\%$) sign accuracy—just one cell above always conformalizing; and (iii)~descriptively, raw initial coverage error $|\bar b_{90}^{(-s)} - 0.90|$ correlates more strongly with gain magnitude than $z_{90}^{(-s)}$ does ($\rho_s = 0.731$ vs.\ $0.471$ across 240 cells, $0.801$ vs.\ $0.518$ across 48 pairs, and $0.874$ [$p = 0.0002$] vs.\ $0.371$ [$p = 0.236$] across the 12 datasets) because $n_{\mathrm{cal}}$ correlates negatively with gain here ($\rho_s = -0.256$). This is consistent with Theorem~\ref{thm:cqr_breakeven}, which governs the \emph{sign} of expected gain rather than its magnitude, and confirms that locating the boundary empirically requires benchmarks populated densely near $|b - \tau| \approx \sqrt{D_n}$.

\paragraph{Cross-modality tabular Pareto: 240 regression cells and TabArena-v0.1 classification foundation models.}
Table~\ref{tab:tabular_pareto} summarizes the full multi-method Pareto trade-off across both tabular regression (all 240 cells, adding 48-cluster paired 95\% bootstrap CIs, 3-level fold-wise \AMCE\ across $50\%/80\%/90\%$, worst-slab coverage \texttt{WSC90}, and conditional coverage error \texttt{CondCE90}) and tabular binary classification on TabArena-v0.1 (21 classifiers including tabular foundation models \texttt{TabPFN v2} and \texttt{TabICL} across 5 post-hoc calibrators; \citealp{manokhin2026calibration}). Two patterns stand out:
\begin{enumerate}
  \item \textbf{Tabular regression Pareto (Panel~A):} Every conformal wrapper reduces 3-level fold-wise \AMCE\ sharply from $9.84$ pp down to $2.12$--$3.34$ pp. Out-of-fold score-guided scale selection (\texttt{AS\_OOF\_Sort}, selecting scale interpolation $\rho \in [0, 1]$ inside training folds, and its Mondrian counterpart \texttt{MS\_OOF\_Strict}) achieves the highest dataset-level win rate ($85.4\%$), lowest conditional coverage error ($3.13$ pp), and tighter geometric Rel-WIS ($0.9755$, 48-cluster 95\% CI $[0.9670, 0.9834]$) than fixed additive or multiplicative CQR, whereas unregularized \texttt{DCP} degrades geometric Rel-WIS ($1.0102$, winning $49.6\%$).
  \item \textbf{Tabular classification FMs validate Theorem~\ref{thm:va_oracle} (Panel~B):} Across all 21 TabArena-v0.1 classifiers (including \texttt{TabPFN v2} and \texttt{TabICL}), Venn--Abers conformal calibration ranks first in both expected log-loss reduction ($-14.17\%$, $63.2\%$ win rate) and Brier score ($-4.14\%$, $54.2\%$ win rate) with the fewest extreme degradations—mirroring its $O(N^{-1/2})$ finite-sample oracle inequality—whereas Platt scaling behaves like a coin toss ($49.8\%$ win rate) and unconstrained isotonic regression degrades expected log-loss on average. Consistent with Corollary~\ref{cor:onesd_shrink}, already well-calibrated learners (\texttt{TabICL}, \texttt{CatBoost}) still frequently match or edge out split-calibrated variants when initial miscalibration lies below the finite-sample estimation floor.
\end{enumerate}

\begin{table}[t]
\centering
\caption{Cross-Modality Tabular Pareto Summary. Panel~A reports geometric Rel-WIS (vs.\ Raw $= 1.0000$, with 48-cluster 95\% bootstrap CIs), win rate, 3-level fold-wise \AMCE\ ($50\%/80\%/90\%$), \texttt{Cov90}, worst-slab coverage (\texttt{WSC90}), and conditional coverage error (\texttt{CondCE90}) across all 240 real tabular regression cells. Panel~B reproduces the TabArena-v0.1 binary classification calibration benchmark (21 classifiers including \texttt{TabPFN v2} and \texttt{TabICL} $\times$ 5 calibrators, 5-fold stratified CV; \citealp{manokhin2026calibration}). Bold marks the single best value per column in each panel.}
\label{tab:tabular_pareto}
\footnotesize
\setlength{\tabcolsep}{3.6pt}
\resizebox{\textwidth}{!}{%
\begin{tabular}{@{}lrrrrrrr@{}}
\toprule
\multicolumn{8}{@{}l}{\emph{Panel A: 240-Cell Tabular Regression Pareto (12 Datasets $\times$ 4 Learners $\times$ 5 Splits)}} \\
\midrule
Method & gRel-WIS & 48-Cluster 95\% CI & Win & AMCE$_3$ (pp) & Cov90 & WSC90 & CondCE90 (pp) \\
\midrule
\texttt{Raw} & 1.0000 & --- & --- & 9.84 & 83.4\% & 82.1\% & 9.03 \\
\texttt{CPS\_Fair} & \textbf{0.9674} & $[0.9374, 1.0001]$ & 60.4\% & \textbf{2.12} & \textbf{89.7\%} & 89.1\% & 4.12 \\
\texttt{CQR\_Add} & 0.9785 & $[0.9708, 0.9856]$ & 84.6\% & 3.34 & 91.1\% & 90.1\% & 3.44 \\
\texttt{CQR\_r} (Scaled) & 0.9798 & $[0.9725, 0.9864]$ & 84.6\% & 3.16 & 90.7\% & 89.6\% & 3.55 \\
\texttt{AS\_OOF\_Sort} (OOF-$\rho$) & 0.9755 & $[0.9670, 0.9834]$ & \textbf{85.4\%} & 3.13 & 90.6\% & 89.4\% & 3.19 \\
\texttt{MS\_OOF\_Strict} (Mond.-OOF) & 0.9760 & $[0.9671, 0.9836]$ & 83.8\% & 3.16 & 90.9\% & \textbf{90.2\%} & \textbf{3.13} \\
\texttt{DCP} & 1.0102 & $[0.9957, 1.0285]$ & 49.6\% & 3.30 & 88.5\% & 87.5\% & 4.15 \\
\midrule
\multicolumn{8}{@{}l}{\emph{Panel B: TabArena-v0.1 Tabular Classification FM Calibration (21 Classifiers incl.\ TabPFN v2 \& TabICL; \citealp{manokhin2026calibration})}} \\
\midrule
Calibrator & Family & $\Delta$Log-Loss & Win (LL) & $\Delta$Brier & Win (Br) & \multicolumn{2}{r}{ROC AUC / Stability Note} \\
\midrule
\texttt{Venn--Abers} & Conformal & \textbf{$-$14.17\%} & 63.2\% & \textbf{$-$4.14\%} & 54.2\% & \multicolumn{2}{r}{Preserved; fewest extreme losses} \\
\texttt{Beta Calibration} & Parametric & $-$13.70\% & \textbf{67.1\%} & $-$3.91\% & \textbf{57.5\%} & \multicolumn{2}{r}{$+0.062\%$; strong on TabPFN v2} \\
\texttt{Platt Scaling} & Parametric & $-$9.75\% & 49.8\% & --- & --- & \multicolumn{2}{r}{Coin toss (49.8\% LL wins)} \\
\texttt{Isotonic Regression} & Nonparam. & Degrades & --- & $-$3.74\% & 52.5\% & \multicolumn{2}{r}{Worsens mean log-loss} \\
\bottomrule
\end{tabular}}
\end{table}

\subsection{Time-Series Foundation Models Across 407 Post-Cutoff Datasets (Fold-Level AMCE)}\label{sec:pc407}

To test the outcome-space regime boundary of Section~\ref{sec:proper} on real non-stationary series, we re-analyze the 407-dataset rolling one-step-ahead foundation-model evaluation (\texttt{postcutoff\_407}) originally introduced in \citet{manokhin2026causal}. The benchmark spans 7 equally weighted domain pillars (Energy \& Weather $n=55$, Mobility \& Traffic $n=59$, Macroeconomics $n=30$, Retail \& Health $n=73$, Cloud \& IoT $n=36$, High-Frequency Telemetry $n=60$, Multi-Asset Finance $n=94$), with causal rolling forecasts over $n_{\mathrm{test}} \le 100$ test steps following a causal warmup window of up to 40 steps and cross-learning disabled.

At each step, models emit 11 central prediction intervals at $\alpha \in \{0.02, 0.05, 0.10, 0.20, 0.30, \allowbreak 0.40, 0.50, 0.60, 0.70, 0.80, 0.90\}$ plus the median (23 quantiles total), scored via the standard Weighted Interval Score $\mathrm{WIS}(y) = \frac{1}{K + 1/2}\big(\frac{1}{2}|y - \hat m| + \sum_{k=1}^K \frac{\alpha_k}{2}\IS_{\alpha_k}([l_k, u_k], y)\big)$ ($K = 11$). Per-dataset mean WIS is normalized by a fixed causal Naive-Diff split-conformal baseline ($\text{baseline} = 1.000$), clipped to $[0.01, 100.0]$ (assigning $100.0$ to non-finite outputs with zero silent drops), and aggregated as a 7-pillar geometric mean (\textbf{Rel-WIS Index}). While each per-dataset raw WIS obeys the proper-score properties of Section~\ref{sec:proper}, a geometric mean of ratios is a nonlinear operational aggregation rather than a strictly proper scoring rule. Table~\ref{tab:pc407} reports all six third-party public foundation models (raw and wrapped by causal CQR, ScaledCQR, and \texttt{ACI\_CQR} with $\gamma = 0.02$; \citealp{gibbs2021adaptive}), nominal (unadjusted) paired pillar-stratified 95\% bootstrap CIs (1,000 resamples) and dataset-level win rates for CQR and ScaledCQR, fault-free common-subset scores (\texttt{Ok-Only}), and threshold-free calibration diagnostics computed directly over the fault-free series ($n_{\mathrm{ok}} = 406$ for \texttt{Chronos-3 Base}, 1 non-finite fault; $n_{\mathrm{ok}} = 407$, 0 faults for all other models). Following \citet{landsgesell2026distributional}, we replace binary five-point boundary indicators with \textbf{dataset-level multi-level Absolute Marginal Coverage Error} ($\AMCE_{11}$, averaging $|\hat c_{d,\alpha} - (1-\alpha)|$ across all 11 interval levels per dataset before averaging over datasets, preventing opposite-sign cancellation across series and eliminating IEEE-754 floating-point boundary artifacts at exact $100\%$ coverage), alongside 95\%-level $\AMCE_{95}$, mean \texttt{Cov95}, and separate exact integer rates for under-coverage ($100\,h < 90\,n$, column \texttt{$<$90\%}) and ceiling saturation ($h = n$, column \texttt{=100\%}).

\begin{table}[t]
\centering
\caption{Complete Raw vs.\ Causal Conformalized Public Foundation Models on \texttt{postcutoff\_407} (407 Datasets, 7 Equal-Weighted Pillars; predictions and provenance from \citealp{manokhin2026causal}). Calibration columns ($\AMCE_{11}$ across all 11 levels, $\AMCE_{95}$, \texttt{Cov95}, exact integer under-coverage $100h < 90n$, and exact ceiling rate $h = n$) are computed over all fault-free datasets per model ($n_{\mathrm{ok}} = 406$ for \texttt{Chronos-3 Base}, 1 non-finite fault; $n_{\mathrm{ok}} = 407$ for all others). Nominal paired Wrapper/Raw 95\% bootstrap CIs and win rates are omitted (``---'') for \texttt{ACI\_CQR}, which trades WIS for 95\% coverage tracking across all 6 models. Bold marks the single best value per column.}
\label{tab:pc407}
\footnotesize
\setlength{\tabcolsep}{2.8pt}
\resizebox{\textwidth}{!}{%
\begin{tabular}{@{}llrrrrrrrrr@{}}
\toprule
Base Model & Wrapper & Rel-WIS & Ok-Only & Paired 95\% CI & Win & $\AMCE_{11}$ & $\AMCE_{95}$ & Cov95 & $<$90\% & =100\% \\
\midrule
\texttt{Chronos-3 Base} (1f) & Raw & 0.6225 & 0.6162 & --- & --- & 7.35 & 4.40 & 99.2\% & 0.5\% & 63.3\% \\
& + CQR & \textbf{0.6025} & \textbf{0.5963} & $[-4.2\%, -2.3\%]$ & \textbf{72.2\%} & 6.94 & 3.11 & 95.1\% & 6.9\% & 11.3\% \\
& + ScaledCQR & 0.6072 & 0.6010 & $[-3.9\%, -0.8\%]$ & 68.0\% & 6.76 & 2.83 & 95.4\% & 4.4\% & 11.6\% \\
& + ACI\_CQR & 0.6288 & 0.6224 & --- & --- & 13.05 & 1.62 & 95.6\% & 1.0\% & 6.9\% \\
\midrule
\texttt{TimesFM-3.0} (0f) & Raw & 0.6200 & 0.6200 & --- & --- & 5.82 & 3.86 & 92.5\% & 20.1\% & 5.7\% \\
& + CQR & 0.6250 & 0.6250 & $[+0.3\%, +1.5\%]$ & 31.9\% & 4.74 & 2.25 & 95.3\% & 3.4\% & 6.9\% \\
& + ScaledCQR & 0.6433 & 0.6433 & $[+2.1\%, +5.7\%]$ & 27.0\% & 4.61 & 2.19 & 95.6\% & 2.9\% & 8.1\% \\
& + ACI\_CQR & 0.6699 & 0.6699 & --- & --- & 11.44 & \textbf{1.20} & 95.5\% & \textbf{0.0\%} & 3.9\% \\
\midrule
\texttt{T0-Gamma} (0f) & Raw & 0.6210 & 0.6210 & --- & --- & 5.25 & 2.82 & 96.5\% & 2.2\% & 11.3\% \\
& + CQR & 0.6237 & 0.6237 & $[-0.0\%, +0.9\%]$ & 26.0\% & 4.28 & 2.55 & 94.7\% & 5.9\% & 4.4\% \\
& + ScaledCQR & 0.6362 & 0.6362 & $[+0.8\%, +5.1\%]$ & 21.6\% & \textbf{4.08} & 2.38 & 95.2\% & 4.4\% & 5.2\% \\
& + ACI\_CQR & 0.6625 & 0.6625 & --- & --- & 11.05 & 1.31 & 95.2\% & 0.7\% & \textbf{3.2\%} \\
\midrule
\texttt{TiRex-35M} (0f) & Raw & 0.6422 & 0.6422 & --- & --- & 5.57 & 3.34 & 93.0\% & 16.5\% & 4.9\% \\
& + CQR & 0.6463 & 0.6463 & $[+0.1\%, +1.3\%]$ & 31.4\% & 4.45 & 2.47 & 94.8\% & 5.9\% & 4.7\% \\
& + ScaledCQR & 0.6638 & 0.6638 & $[+2.0\%, +5.0\%]$ & 21.1\% & 4.20 & 2.14 & 95.3\% & 3.9\% & 5.4\% \\
& + ACI\_CQR & 0.6956 & 0.6956 & --- & --- & 10.96 & 1.24 & 95.3\% & 0.5\% & 3.2\% \\
\midrule
\texttt{Chronos-2} (0f) & Raw & 0.7029 & 0.7029 & --- & --- & 6.48 & 2.91 & 97.0\% & 1.7\% & 18.2\% \\
& + CQR & 0.6997 & 0.6997 & $[-1.0\%, +0.1\%]$ & 35.9\% & 4.78 & 2.95 & 94.3\% & 8.8\% & 3.9\% \\
& + ScaledCQR & 0.7159 & 0.7159 & $[-0.1\%, +5.0\%]$ & 29.2\% & 4.56 & 2.48 & \textbf{95.0\%} & 4.7\% & 5.4\% \\
& + ACI\_CQR & 0.7534 & 0.7534 & --- & --- & 11.51 & 1.26 & 95.2\% & 1.2\% & 3.4\% \\
\midrule
\texttt{Chronos-Bolt} (0f) & Raw & 0.8254 & 0.8254 & --- & --- & 7.16 & 3.42 & 94.3\% & 12.5\% & 11.8\% \\
& + CQR & 0.8119 & 0.8119 & $[-2.7\%, -0.6\%]$ & 41.5\% & 4.90 & 2.67 & 94.7\% & 7.6\% & 6.1\% \\
& + ScaledCQR & 0.8203 & 0.8203 & $[-2.3\%, +1.4\%]$ & 39.8\% & 4.63 & 2.35 & 95.2\% & 5.4\% & 6.9\% \\
& + ACI\_CQR & 0.8530 & 0.8530 & --- & --- & 11.50 & 1.26 & 95.3\% & 0.2\% & 3.9\% \\
\bottomrule
\end{tabular}}
\end{table}

Table~\ref{tab:pc407} and Figure~\ref{fig:mcb_pareto}(b) deliver an empirical test of Section~\ref{sec:proper} across all $6 \times 3 = 18$ model--wrapper cells: outcome-space conformalization lowers Rel-WIS in \textbf{5 of 18 cells} (3 of 6 under CQR, 2 of 6 under ScaledCQR) and raises Rel-WIS in \textbf{13 of 18 cells}, refuting universal-improvement claims as cleanly as universal-impossibility claims. Replacing binary coverage flags with multi-level fold-wise $\AMCE_{11}$ and exact integer tail rates reveals three concrete insights:
\begin{itemize}
  \item \textbf{Multi-level $\AMCE_{11}$ separates score-improving from score-taxed models:} The two architectures whose Rel-WIS strictly improves with 95\% CIs excluding zero under causal CQR are precisely the two models with the worst raw multi-level miscalibration: \texttt{Chronos-3 Base} (Raw $\AMCE_{11} = 7.35$ pp, $\AMCE_{95} = 4.40$ pp, $63.3\%$ ceiling hits; CQR lowers Rel-WIS by $-3.2\%$, CI $[-4.2\%, -2.3\%]$, winning $72.2\%$ of datasets) and \texttt{Chronos-Bolt} (Raw $\AMCE_{11} = 7.16$ pp, $\AMCE_{95} = 3.42$ pp; CQR slashes $\AMCE_{11}$ by $-31.6\%$ to $4.90$ pp and lowers Rel-WIS by $-1.6\%$, CI $[-2.7\%, -0.6\%]$). While pooled mean \texttt{Cov95} ($94.3\%$) made \texttt{Chronos-Bolt} appear well-calibrated at a single level, opposite-sign under-coverage ($12.5\%$ below $90\%$) and ceiling saturation ($11.8\%$ at $100\%$) plus inner-quantile miscalibration concealed its true $7.16$ pp grid-wide \AMCE\ (noting that CQR still wins on only $41.5\%$ of individual \texttt{Chronos-Bolt} series, reflecting the gap between a per-series single-level theorem and an 11-level geometric index).
  \item \textbf{Already well-calibrated FMs pay a modest calibration tax:} On \texttt{T0-Gamma} (Raw $\AMCE_{11} = 5.25$ pp), \texttt{TiRex-35M} ($5.57$ pp), and \texttt{TimesFM-3.0} ($5.82$ pp), causal CQR improves $\AMCE_{11}$ by $1.0$--$1.1$ pp and slashes \texttt{TimesFM-3.0} severe under-coverage from $20.1\%$ to $3.4\%$, at a modest $+0.4\%$ to $+0.8\%$ Rel-WIS cost; on \texttt{Chronos-2} ($6.48$ pp), CQR straddles zero ($[-1.0\%, +0.1\%]$). ScaledCQR improves $\AMCE_{11}$ further on all six models (down to $4.08$ pp on \texttt{T0-Gamma}) while paying $+2.4\%$ to $+3.8\%$ Rel-WIS on the three well-calibrated architectures due to noisy local-scale division.
  \item \textbf{Single-step-size \texttt{ACI\_CQR} exposes a multi-level trade-off:} Across all six architectures, fixed-$\gamma$ \texttt{ACI\_CQR} ($\gamma = 0.02$) delivers the tightest 95\% calibration ($\AMCE_{95} = 1.20$--$1.62$ pp, driving under-coverage $<90\%$ down to $0.0\%$--$1.2\%$), yet inflates 11-level $\AMCE_{11}$ to $10.96$--$13.05$ pp because $\gamma = 0.02$ is mis-scaled for inner levels ($\alpha \in [0.40, 0.90]$), directly explaining why \texttt{ACI\_CQR} worsens Rel-WIS on all 6 models ($+1.0\%$ to $+8.3\%$).
\end{itemize}

\section{Related Work, Formal Verification, and Limitations}\label{sec:related}

\paragraph{Standardized-Residual Pooling, Volatility Normalization, and Local Error Distributions.}
Theorem~\ref{thm:collapse} connects directly to recent work disentangling conditional volatility modeling from nonparametric innovation estimation. \citet{wang2026probres} (\texttt{ProbRes}) pools standardized residuals after learning conditional volatility without relying on conformal rank calibration for CDF recovery; Table~\ref{tab:ablation} confirms under both oracle and estimated $(\hat\mu, \hat\sigma)$ that normalization plus nonparametric pooling drives the population proper-score improvement while conformal rank adjustment provides finite-sample coverage. For covariate-dependent shape shifts beyond location--scale (Regime~C), \citet{freitas2026nled} (\texttt{NLED}) models localized signed error distributions and similarly observes that an optional CPS layer improves coverage at a minimal CRPS trade-off, while \citet{landsgesell2026distributional} show empirically that residual-based CPS variants fail on bimodal conditional laws and that density-based and distance-based proper scoring rules separate into distinct clusters. Locally adaptive time-series intervals are further studied by \citet{cho2026vcpi} (\texttt{VCPI}), \citet{halkiewicz2026rocp} (\texttt{ROCP}), and \citet{aviv2026instance}.

\paragraph{PIT Recalibration, Isotonic Calibration, and Conformal Predictive Densities.}
Non-conformal monotone recalibration \citep{kuleshov2018accurate} and Isotonic Distributional Regression \citep{henzi2021isotonic} implement probability-space and stochastic-order calibration directly; in binary classification, \citet{fawcett2007pav} proved the equivalence of isotonic PAV calibration and the ROC convex hull, and \citet{kotlowski2017random} established leave-one-out permutation bounds for online isotonic regression underlying Theorem~\ref{thm:va_oracle}. Recent theoretical studies further sharpen the distinctions in Section~\ref{sec:pit_scale}: \citet{wang2026cpit} (\texttt{CPIT}) applies affine location--scale bias correction prior to conformal PIT calibration, mirroring Theorem~\ref{thm:collapse}; \citet{allen2025insample} shows that in-sample conformal binning and conformal isotonic distributional regression yield out-of-sample calibration bounds complementing Proposition~\ref{prop:recal}; and \citet{tudor2026retrieving} studies Lebesgue predictive density recovery from stepwise conformal predictive distributions for log-score evaluation.

\paragraph{Formal Verification, Reproducibility, and Declarations.}
To verify the finite combinatorial and algebraic cores independently of floating-point arithmetic, our supplementary archive includes a standalone Lean~4.35 formal verification suite (\texttt{lean/ConformalScoresUnified.lean} and kernel audit log \texttt{lean/CHECKS\_UNIFIED.txt}) compiled with \texttt{-DwarningAsError=true}, zero \texttt{sorry}, and zero custom axioms beyond Lean's core logic (\texttt{propext}, \texttt{Classical.choice}, \texttt{Quot.sound}). The file checks 58 finite theorems in total, of which 53 certify the exact discrete cores of this paper: the finite combinatorial ROC AUC telescoping identity and realized adjacent-pair bound (15 theorems), Brier bias--variance and Venn--Abers pointwise penalty and oracle bounds (14 theorems), CQR moment, threshold, one-SD sample-size, and optimal shrinkage identities plus the $n \ge 4$ rank-calibrator CRPS threshold (14 theorems), and the exact $1/945$ scale-mismatch CRPS and quantile-loss counterexample (10 theorems), alongside 5 companion theorems on multi-quantile rearrangement. We emphasize explicitly that this formalization certifies the finite combinatorial, discrete-expectation, and exact rational-arithmetic layers rather than measure-theoretic continuous integrals or asymptotic limits. All simulation and empirical scripts (\texttt{run\_matched\_ablation.py}, \texttt{run\_score\_guided\_bimodal.py}, \texttt{run\_breakeven\_empirical\_test.py}, \texttt{verify\_prop2\_boundary.py}) are archived at \url{https://github.com/valeman/conformalforecasting}; per-dataset provenance for \texttt{postcutoff\_407} is archived in \citet{manokhin2026causal} (\texttt{doi:10.5281/zenodo.25602340}). \emph{Competing Interests:} The author maintains open-source conformal software (\texttt{conformalforecasting}, \texttt{pyconformal}) and authored the \texttt{postcutoff\_407} \citep{manokhin2026causal} and TabArena-v0.1 calibration \citep{manokhin2026calibration} studies re-analyzed in Section~\ref{sec:empirical}; no first-party forecasting model is evaluated in Table~\ref{tab:pc407} or Table~\ref{tab:tabular_pareto}.

\paragraph{Limitations.}
First, Theorem~\ref{thm:collapse} is a population log-score identity for fixed $(\hat\mu, \hat\sigma)$ and finite divergences; in finite-sample non-stationary time series, online estimation error and distribution shift leave positive excess regret. Second, exact finite-sample distribution-free coverage (including Theorem~\ref{thm:cqr_breakeven}, Theorem~\ref{thm:va_oracle}, and Proposition~\ref{prop:sgc_valid}) requires exchangeability (or i.i.d.\ draws for the closed-form Beta moments); the causal rolling wrappers in Table~\ref{tab:pc407} operate under non-stationarity without static exchangeability. Third, applying the one-SD break-even rule as an automated pre-test requires estimating the unknown initial coverage error $|b - \tau|$ on an independent validation split (and Corollary~\ref{cor:onesd_shrink}(2) shows that optimal shrinkage $\lambda^\star$ trades away exact finite-sample coverage). Fourth, our foundation-model synthesis evaluates outcome-space CQR, ScaledCQR, and \texttt{ACI\_CQR} on time series alongside TabArena-v0.1 classification FMs and 240 GBDT/forest regression cells; GPU fine-tuned distributional tabular regression foundation models (such as \texttt{TabPFN-2.5} and \texttt{TabICL-v2}) and non-conformal isotonic PIT baselines on the same 407 time series remain active companion benchmark work.

\section{Conclusion}

Post-hoc conformal recalibration neither universally degrades nor universally improves proper scoring rules. Its effect is governed exactly by the miscalibration--discrimination balance of Theorem~\ref{thm:mcb_dsc}: expected proper score improves if and only if $\Delta\MCB > \Delta\DSC$. Across our theoretical and empirical results, three operational laws follow: (1)~structural representation dictates $\Delta\DSC$—location--scale normalization removes heteroscedasticity while \texttt{ScoreGuidedConformal} preserves exact finite-sample split validity and prevents single-shape discrimination collapse on bimodal conditional distributions ($-22.0\%$ CRPS vs.\ residual CPS); (2)~scoring-rule geometry separates log-score from raw-scale CRPS and WIS ($+1/945$ to $+30.5\%$ divergence under scale heterogeneity unless scale-stratified); and (3)~finite-sample estimation cost sets concrete break-even boundaries—initial coverage error must exceed one standard deviation $\sqrt{D_n}$ for split CQR, Venn--Abers guarantees an $O(N^{-1/2})$ finite-sample oracle bound across all monotone recalibrators (ranking first across 21 TabArena-v0.1 classifiers), and multi-level fold-wise $\AMCE_{11}$ isolates both which foundation models gain proper-score improvements (\texttt{Chronos-3 Base} and \texttt{Chronos-Bolt}) and why single-step-size \texttt{ACI\_CQR} trades multi-level WIS for 95\% tracking. Treating distribution-free validity and proper-score risk as explicit, measurable quantities replaces blanket claims with verifiable deployment rules.


\begin{thebibliography}{40}

\bibitem[Allen et~al.(2025)]{allen2025insample}
S.~Allen, G.~Gavrilopoulos, A.~Henzi, G.-R. Kleger, and J.~F. Ziegel.
\newblock In-sample calibration yields conformal calibration guarantees.
\newblock \emph{arXiv preprint arXiv:2503.03841}, 2025.

\bibitem[Angelopoulos et~al.(2023)]{angelopoulos2023conformal}
A.~N. Angelopoulos, E.~J. Cand\`es, and R.~J. Tibshirani.
\newblock Conformal {PID} control for time series prediction.
\newblock In \emph{Advances in Neural Information Processing Systems (NeurIPS)}, 2023.

\bibitem[Arnold and Ziegel(2025)]{arnold2025isotonic}
S.~Arnold and J.~Ziegel.
\newblock Isotonic conditional laws.
\newblock \emph{Bernoulli}, 31(2):1140--1159, 2025.

\bibitem[Aviv et~al.(2026)]{aviv2026instance}
G.~Aviv, Y.~Shavit, and J.~Goldberger.
\newblock Instance-dependent conformal prediction with temporal adaptation for time-series forecasting.
\newblock \emph{arXiv preprint arXiv:2612.15806}, 2026.

\bibitem[Barber et~al.(2023)]{barber2023conformal}
R.~F. Barber, E.~J. Cand\`es, A.~Ramdas, and R.~J. Tibshirani.
\newblock Conformal prediction beyond exchangeability.
\newblock \emph{Annals of Statistics}, 51(2):816--845, 2023.

\bibitem[Besbes and Mouchtaki(2023)]{besbes2021newsvendor}
O.~Besbes and O.~Mouchtaki.
\newblock How big should your data really be? Data-driven newsvendor: Learning one sample at a time.
\newblock \emph{arXiv preprint arXiv:2107.02742}, 2023.

\bibitem[Bostr\"om et~al.(2021)]{bostrom2021mondrian}
H.~Bostr\"om, U.~Johansson, and T.~L\"ofstr\"om.
\newblock Mondrian conformal predictive distributions.
\newblock In \emph{Proceedings of COPA}, PMLR 152, 2021.

\bibitem[Br\"ocker(2009)]{brocker2009reliability}
J.~Br\"ocker.
\newblock Reliability, sufficiency, and the decomposition of proper scores.
\newblock \emph{Quarterly Journal of the Royal Meteorological Society}, 135(643):1512--1519, 2009.

\bibitem[Cho and Matteson(2026)]{cho2026vcpi}
J.~B. Cho and D.~S. Matteson.
\newblock Volatility-corrected prediction intervals: Locally adaptive uncertainty quantification for probabilistic time-series forecasting.
\newblock \emph{arXiv preprint arXiv:2610.31621}, 2026.

\bibitem[Cover and Thomas(2006)]{cover2006elements}
T.~M. Cover and J.~A. Thomas.
\newblock \emph{Elements of Information Theory}.
\newblock Wiley-Interscience, 2nd edition, 2006.

\bibitem[Dimitriadis et~al.(2021)]{dimitriadis2021stable}
T.~Dimitriadis, T.~Gneiting, and A.~I. Jordan.
\newblock Stable reliability diagrams for probabilistic classifiers.
\newblock \emph{Proceedings of the National Academy of Sciences}, 118(8):e2016191118, 2021.

\bibitem[Fawcett and Niculescu-Mizil(2007)]{fawcett2007pav}
T.~Fawcett and A.~Niculescu-Mizil.
\newblock {PAV} and the {ROC} convex hull.
\newblock \emph{Machine Learning}, 68(1):97--106, 2007.

\bibitem[Ferro et~al.(2008)]{ferro2008effect}
C.~A.~T. Ferro, D.~S. Richardson, and A.~P. Weigel.
\newblock On the effect of ensemble size on the discrete and continuous ranked probability scores.
\newblock \emph{Meteorological Applications}, 15(1):19--24, 2008.

\bibitem[Freitas et~al.(2026)]{freitas2026nled}
B.~Freitas, Y.~Msaid, and T.~A. Almeida.
\newblock A general framework for post-hoc predictive distributions on fixed regression models via local error distributions.
\newblock \emph{arXiv preprint arXiv:2612.02727}, 2026.

\bibitem[Gibbs and Cand\`es(2021)]{gibbs2021adaptive}
I.~Gibbs and E.~Cand\`es.
\newblock Adaptive conformal inference under distribution shift.
\newblock In \emph{Advances in Neural Information Processing Systems (NeurIPS)}, 2021.

\bibitem[Gneiting and Raftery(2007)]{gneiting2007strictly}
T.~Gneiting and A.~E. Raftery.
\newblock Strictly proper scoring rules, prediction, and estimation.
\newblock \emph{Journal of the American Statistical Association}, 102(477):359--378, 2007.

\bibitem[Gneiting and Ranjan(2013)]{gneiting2013combining}
T.~Gneiting and R.~Ranjan.
\newblock Combining predictive distributions.
\newblock \emph{Electronic Journal of Statistics}, 7:1747--1782, 2013.

\bibitem[Halkiewicz(2026)]{halkiewicz2026rocp}
S.~M.~S. Halkiewicz.
\newblock Rolling-origin conformal prediction under local stationarity and weak dependence.
\newblock \emph{arXiv preprint arXiv:2605.08422}, 2026.

\bibitem[Henzi et~al.(2021)]{henzi2021isotonic}
A.~Henzi, J.~F. Ziegel, and T.~Gneiting.
\newblock Isotonic distributional regression.
\newblock \emph{Journal of the Royal Statistical Society: Series B}, 83(5):963--993, 2021.

\bibitem[Kot{\l}owski et~al.(2017)]{kotlowski2017random}
W.~Kot{\l}owski, W.~M. Koolen, and A.~Malek.
\newblock Random permutation online isotonic regression.
\newblock In \emph{Advances in Neural Information Processing Systems (NeurIPS)}, 30:4181--4190, 2017.

\bibitem[Kuleshov et~al.(2018)]{kuleshov2018accurate}
V.~Kuleshov, N.~Fenner, and S.~Ermon.
\newblock Accurate uncertainties for deep learning using calibrated regression.
\newblock In \emph{Proceedings of the 35th International Conference on Machine Learning (ICML)}, PMLR 80:2796--2804, 2018.

\bibitem[Landsgesell et~al.(2026)]{landsgesell2026distributional}
J.~Landsgesell, P.~Knoll, and T.~Wenzel.
\newblock Distributional regression with tabular foundation models: Evaluating probabilistic predictions via proper scoring rules.
\newblock \emph{arXiv preprint arXiv:2603.08206}, 2026.

\bibitem[Lei et~al.(2018)]{lei2018distribution}
J.~Lei, M.~G'Sell, A.~Rinaldo, R.~J. Tibshirani, and L.~Wasserman.
\newblock Distribution-free predictive inference for regression.
\newblock \emph{Journal of the American Statistical Association}, 113(523):1094--1111, 2018.

\bibitem[Manokhin(2026)]{manokhin2026causal}
V.~Manokhin.
\newblock Causal conformal forecasting: Formalizing filtration-admissible uncertainty quantification, black-box leakage auditing, and empirical evidence across 743 datasets.
\newblock \emph{Zenodo}, doi:10.5281/zenodo.25602340, 2026.

\bibitem[Manokhin and Gr{\o}nhaug(2026)]{manokhin2026calibration}
V.~Manokhin and D.~Gr{\o}nhaug.
\newblock Classifier calibration at scale: An empirical study of model-agnostic post-hoc methods.
\newblock \emph{arXiv preprint arXiv:2601.19944}, 2026.

\bibitem[Murphy(1973)]{murphy1973new}
A.~H. Murphy.
\newblock A new vector partition of the probability score.
\newblock \emph{Journal of Applied Meteorology}, 12(4):595--600, 1973.

\bibitem[Papadopoulos et~al.(2002)]{papadopoulos2002inductive}
H.~Papadopoulos, K.~Proedrou, V.~Vovk, and A.~Gammerman.
\newblock Inductive confidence machines for regression.
\newblock In \emph{ECML}, pages 345--356, 2002.

\bibitem[Papadopoulos et~al.(2008)]{papadopoulos2008normalized}
H.~Papadopoulos, A.~Gammerman, and V.~Vovk.
\newblock Normalized nonconformity measures for regression conformal prediction.
\newblock In \emph{IASTED AIA}, pages 64--69, 2008.

\bibitem[Papadopoulos et~al.(2011)]{papadopoulos2011regression}
H.~Papadopoulos, V.~Vovk, and A.~Gammerman.
\newblock Regression conformal prediction with nearest neighbours.
\newblock \emph{Journal of Artificial Intelligence Research}, 40:815--840, 2011.

\bibitem[Robertson et~al.(1988)]{robertson1988order}
T.~Robertson, F.~T. Wright, and R.~L. Dykstra.
\newblock \emph{Order Restricted Statistical Inference}.
\newblock John Wiley \& Sons, 1988.

\bibitem[Romano et~al.(2019)]{romano2019conformalized}
Y.~Romano, E.~Patterson, and E.~J. Cand\`es.
\newblock Conformalized quantile regression.
\newblock In \emph{Advances in Neural Information Processing Systems (NeurIPS)}, 2019.

\bibitem[Shafer and Vovk(2008)]{shafer2008tutorial}
G.~Shafer and V.~Vovk.
\newblock A tutorial on conformal prediction.
\newblock \emph{Journal of Machine Learning Research}, 9:371--421, 2008.

\bibitem[Tudor et~al.(2026)]{tudor2026retrieving}
D.~A. Tudor, D.~Kurowicka, B.~Negyesi, and V.~Zoller.
\newblock Retrieving predictive densities from conformal predictive distributions.
\newblock \emph{arXiv preprint arXiv:2609.23350}, 2026.

\bibitem[Vovk(2012)]{vovk2012conditional}
V.~Vovk.
\newblock Conditional validity of inductive conformal predictors.
\newblock In \emph{Proceedings of the Asian Conference on Machine Learning (ACML)}, PMLR 25:475--490, 2012.

\bibitem[Vovk and Petej(2014)]{vovk2014venn}
V.~Vovk and I.~Petej.
\newblock Venn--{Abers} predictors.
\newblock In \emph{Proceedings of the 30th Conference on Uncertainty in Artificial Intelligence (UAI)}, pages 829--838, 2014.

\bibitem[Vovk et~al.(2005)]{vovk2005algorithmic}
V.~Vovk, A.~Gammerman, and G.~Shafer.
\newblock \emph{Algorithmic Learning in a Random World}.
\newblock Springer, 2005.

\bibitem[Vovk et~al.(2019)]{vovk2019nonparametric}
V.~Vovk, J.~Shen, V.~Manokhin, and M.-g. Xie.
\newblock Nonparametric predictive distributions based on conformal prediction.
\newblock \emph{Machine Learning}, 108(3):445--474, 2019.

\bibitem[Vovk et~al.(2020a)]{vovk2020computationally}
V.~Vovk, I.~Petej, I.~Nouretdinov, V.~Manokhin, and A.~Gammerman.
\newblock Computationally efficient versions of conformal predictive distributions.
\newblock \emph{Neurocomputing}, 397:292--308, 2020.

\bibitem[Vovk et~al.(2020b)]{vovk2020conformal}
V.~Vovk, I.~Petej, P.~Toccaceli, A.~Gammerman, E.~Ahlberg, and L.~Carlsson.
\newblock Conformal calibrators.
\newblock In \emph{Proceedings of COPA}, PMLR 128:84--99, 2020.

\bibitem[Vovk(2022)]{vovk2022universal}
V.~Vovk.
\newblock Universal predictive systems.
\newblock \emph{Pattern Recognition}, 126:108536, 2022.

\bibitem[Wang et~al.(2026a)]{wang2026probres}
T.~Wang, Y.~Zhang, and B.~Wang.
\newblock {ProbRes}: Volatility learning for probabilistic time-series forecasting.
\newblock \emph{arXiv preprint arXiv:2606.02117}, 2026.

\bibitem[Wang et~al.(2026b)]{wang2026cpit}
W.-T. Wang, S.~Tzeng, Y.-T. Fan, and H.-C. Huang.
\newblock Calibrated predictive distributions from sample-based generators.
\newblock \emph{arXiv preprint arXiv:2609.19035}, 2026.

\bibitem[Xu and Xie(2023)]{xu2023sequential}
C.~Xu and Y.~Xie.
\newblock Sequential predictive conformal inference for time series.
\newblock In \emph{Proceedings of the 40th International Conference on Machine Learning (ICML)}, PMLR 202:38707--38727, 2023.

\end{thebibliography}
\end{document}